\documentclass[11pt]{article}

\usepackage[preprint]{acl}

\usepackage{times}
\usepackage{latexsym}

\usepackage[T1]{fontenc}

\usepackage[utf8]{inputenc}

\usepackage{microtype}

\usepackage{inconsolata}

\usepackage{graphicx}
\usepackage{tabularx}
\usepackage{array}
\usepackage{booktabs}

\usepackage{siunitx}

\title{LFBx: A Fluency Benchmark from Post-Edits and Synthetic Distractors for 23 European Languages}

\author{
  \textbf{Tapio Nojonen\textsuperscript{1}},
  \textbf{Maria Barrett\textsuperscript{2}},
  \textbf{Jonathan Burdge\textsuperscript{2}},
  \textbf{Federica Gamba\textsuperscript{3}},
  \textbf{Filip Ginter\textsuperscript{1}},
  \\
  \textbf{Marko Hlavat{\'y}\textsuperscript{3}},
  \textbf{Jenna Kanerva\textsuperscript{1}},
  \textbf{V{\v{e}}ra Kloudov{\'a}\textsuperscript{3}},
  \textbf{Veronika Laippala\textsuperscript{1}},
  \textbf{Anna Lokrantz\textsuperscript{4}},
  \\
  \textbf{Lucie Pol{\'a}kov{\'a}\textsuperscript{3}},
  \textbf{Sampo Pyysalo\textsuperscript{1}},
  \textbf{Georgios Stampoulidis\textsuperscript{2}},
  \textbf{Daniel Zautner\textsuperscript{2}}
\\
 \textsuperscript{1}\text{University of Turku, Finland};
 \textsuperscript{2}AMD Silo AI;
 \textsuperscript{3}\text{Charles University, Prague};
 \textsuperscript{4}AI Sweden
\\
 \small{
   \textbf{Correspondence:} \href{mailto:tenojo@utu.fi}{tenojo@utu.fi}
 }
}

\begin{document}
\maketitle
\begin{abstract}

We introduce the Multilingual Lingsoft Fluency Benchmark (LFBx), which tests whether models identify the most fluent continuation in context. It uses professional post-edits of machine-translated EU legal summaries in 23 European languages. We create a linguistically motivated definition of fluency and manually identify fluency-only post-edits in eight languages. We then extend coverage to the remaining 15 languages using LLMs with in-context learning. LFBx consists of two tasks: continuation-scored cloze for base models and round-robin pairwise preference for instruction-tuned models. Each test item contrasts the post-edit with the original machine translation and five synthetic distractors. The tasks separate models of similar sizes, with English-focused models being the weakest. Original machine translation is a challenging distractor even for strong models, while local reformulations and redundant insertions are the hardest synthetic distractors for several models. Native human annotators prefer post-edits over distractors in $92.5\%$ of nearly 800 pairwise comparisons. In a separate comparison across 11 languages, monolingual models trained on machine-translated data underperform size- and training-budget-matched models trained on cleaned web data by 11.7 percentage points. 

\end{abstract}

\section{Introduction}

Detecting and outputting native-like fluent language is important in many downstream applications of LLMs. In machine translation (MT), fluency, meaning how naturally a text reads, is separated from adequacy, or how faithfully a translation conveys the meaning of a source. Previous studies have shown that popular MT metrics tend to align with adequacy over fluency \citep{shayegh_feeding_2025}, leaving text fluency somewhat under-resourced. Multilingual benchmarks typically emphasize short sentences with a focus on grammatical acceptability \citep{jumelet_multiblimp_2026, zhang_2024_mela} or have limited non-English test samples \citep{whitehouse_menlo_2025}. To address the existing gap in multilingual fluency benchmarks, we present the Multilingual Lingsoft Fluency Benchmark (LFBx) for 23 European languages, including Maltese, Irish, and Slovenian.

LFBx is based on pairs of machine translations (MT) and professionally post-edited machine translations (PEMT) of European legal summaries\footnote{\url{https://eur-lex.europa.eu/browse/summaries.html}} from the Lingsoft-EU Summaries PEMT Corpus\footnote{The whole corpus is not yet released to the public.}. Post-edits can affect adequacy, fluency, or both. As such, we determined a linguistic definition of fluency and crafted annotation guidelines to identify fluency-only post-edits using nine edit categories. Using these guidelines, the test sets for eight languages are manually annotated and we extend coverage to the rest by using LLMs with in-context learning. 

LFBx provides a continuation-scored cloze task for base models and a round-robin pairwise task for instruction-tuned (IT) models. Both are intended to be run as five-shot tasks. Across evaluated models, scores in both tasks vary substantially even among models of similar sizes. Stronger models rarely fall for most synthetic distractors, and MT remains difficult for all models. We also evaluate different pretraining checkpoints of Prelude 9B \citep{openeurollm_2026_prelude9b} and compare size-matched monolingual models trained on machine-translated or cleaned web data. Models trained on machine-translated data perform worse in nine out of 11 languages, and more often rank the raw MT highest. LFBx is publicly available. 

\subsection*{Contributions}
\begin{itemize}
    \item \textbf{We present a new fluency benchmark for 23 European languages.} Each item compares the professional post-edit (i.e. the gold fluency segment) with the raw MT and with five synthetic distractors of known edit types. It has two formats: a cloze task for base models and a round-robin pairwise task for instruction-tuned models.
    \item \textbf{An annotation scheme for fluency-only edits.} We give a fluency definition based on MQM and an annotation scheme with nine categories. Together, they let us keep only post-edits that change fluency and not meaning. We also show that this filtering can be extended to unannotated languages with LLM in-context learning.
    \item \textbf{Evidence on how training data affects fluency.} Models trained on machine-translated data are less sensitive to the disfluencies in raw MT than size-matched models trained on web data. This is relevant to the growing use of translated data for pretraining models in languages other than English.
\end{itemize}

\section{Background}

Fluency definitions vary across tasks and datasets. For example, in summarization, multiple datasets define fluency as relating to grammatical, well-written language \citep{fabbri_summeval_2021, sottana_evaluation_2023, gao_dialsummeval_2022}. In others, such as data-to-text generation, fluency has been more closely linked to natural-sounding language \citep{gardent_webnlg_2017, castro_ferreira_2020_2020}. In machine translation, fluency is often associated with grammatical features that can be judged from the text itself, such as punctuation, spelling, or internal consistency \citep{freitag_experts_2021, koehn_manual_2006}. 

All of these definitions frame fluency as a part of overall text quality which can be evaluated from the text itself without references. Especially in machine translation, fluency is distinguished from adequacy, which is used to measure how well a translation represents its source text \citep{koehn_manual_2006}. In practice, translation quality evaluation has focused more on adequacy than standalone fluency \citep{bojar_proceedings_2016} and even meta-evaluations have emphasized adequacy \citep{shayegh_feeding_2025}.

\subsection{Our fluency definition}

The definition of fluency used for the LFBx benchmark is based on the approach to machine translation evaluation adopted in the Multidimensional Quality Metrics (MQM) framework: “fluency is understood as referring to features such as grammaticality, clarity, and format that apply to any text, regardless of its status as a translation” \citep{burchardt-2013-multidimensional}, see also~\ref{sec:human-annotation} below. This means that the fluency of a (target) text is independent of the source text and of the adequacy (accuracy, or fidelity) of the translation in terms of informational content. From the reader's perspective, a fluent text is perceived by native speakers as acceptable and natural and can be read without difficulty or disruption. This understanding is also consistent with the fluency definition of \citet{shayegh_feeding_2025} in terms of “grammatical correctness and naturalness (of the translation)”.

\section{Our dataset}
\label{sec:dataset}

LFBx is based on the Lingsoft-EU Summaries PEMT Corpus, which consists of translation work on legal summaries of the European Union in 23 European languages. This data by Lingsoft contains triplets of original English legal summaries, machine translated versions of the summaries, and post-edited versions of the MTs produced by professional translators for each language. These texts in these triplets, also called text units, can vary in length, ranging from single-word headings to paragraphs. The MTs were done using Lingsoft's own translation model and the data has been worked on from 2016 to 2025.

\subsection{Human annotation} \label{sec:human-annotation}
For creating a fluency focused benchmark, we separated post edits affecting fluency from those affecting adequacy using single-annotations by native or near-native speakers. In order to keep the annotation feasible and to make the texts comparable among languages, we chose 6 documents that had MT-PEMT pairs in each of the 23 languages as a human-annotated test set. Table \ref{tab:lfbx-test-split-sizes} shows the full size of the test splits in LFBx. In this paper, we only focus on the shared test split. The choice of single-annotation is motivated by the fact that this is a secondary annotation used merely for subsetting the human expert annotation.

\begin{table}[ht]
    \centering
    \begin{tabular}{@{}lrr@{}}
        \toprule
        \textbf{Test set} & \textbf{Text units} & \textbf{Test items} \\
        \midrule
        Shared & 13,418 & 4,595 \\        
        Broad  & 51,210 & 14,675 \\
        \bottomrule
    \end{tabular}
    \caption{LFBx test sets from the professionally post-edited Lingsoft-EU Summaries PEMT Corpus (516,234 text units before preprocessing). Both cover 23 languages. The table gives deduplicated units and final test items. See Appendix \ref{app:ds-numbers} a per-language breakdown.}
    \label{tab:lfbx-test-split-sizes}
\end{table}


\subsubsection*{Annotation guidelines} \label{sec:ann-guidelines}

\noindent Our manual annotation was conducted in 8 languages (Czech, Danish, Finnish, German, Greek, Italian, Slovak, and Swedish). Annotators compared three versions of each text unit: the English source text, the raw MT output, and the PEMT. The annotation followed a multi-label classification approach in which each PEMT could receive up to three fluency labels, reflecting the different linguistic phenomena addressed during post-editing and allowing annotators to capture multiple types of fluency-related edits within a single unit.

Fluency-related edits were classified using an annotation scheme adapted from the Multidimensional Quality Metrics (MQM) framework \citep{burchardt-2013-multidimensional}, modified to suit the objectives of the benchmark. Translation adequacy was assessed separately using a binary distinction that indicated whether the text unit (also) contained an adequacy-related issue, without further categorization of such issues. For the fluency-only subset used for LFBx, all text units with adequacy altering edits have been excluded (Table \ref{tab:lfbx-manual-annotation-counts}).

The resulting manual annotation scheme comprised 9 main categories: \textit{style}, \textit{inconsistency}, \textit{spelling}, \textit{mechanical edits}, \textit{punctuation}, \textit{grammar}, \textit{locale violation}, \textit{reformulation}, and \textit{insertion / deletion improving fluency}. The \textit{grammar} category was further divided into five subcategories: morphology, agreement, word order, collocations, and other grammatical phenomena. The definitions for all categories are given in Appendix \ref{app:h-annotation-details}.

\begin{table}[t]
	\centering
	\small
	\setlength{\tabcolsep}{3.5pt}
	\begin{tabular}{@{}lrrrr@{}}
	\toprule
	Language & \shortstack{Source\\units} & \shortstack{Improved\\post-edits} & \shortstack{Fluency\\only} & \shortstack{Test\\items} \\
	\midrule
	Czech (CS)    & 488 & 356 & 180 & 158 \\
	Danish (DA)   & 542 & 305 & 135 & 124 \\
	German (DE)   & 627 & 468 & 363 & 316 \\
	Greek (EL)    & 587 & 551 & 211 & 184 \\
	Finnish (FI)  & 643 & 505 & 245 & 223 \\
	Italian (IT)  & 623 & 473 & 281 & 264 \\
	Slovak (SK)   & 621 & 454 &  75 &  62 \\
	Swedish (SV)  & 649 & 404 & 345 & 302 \\
	\midrule
	Total & 4,780 & 3,516 & 1,835 & 1,633 \\
	\bottomrule
	\end{tabular}
	\caption{From manual annotation to shared-test items. The columns count source units after de-duplication, post-edits judged to improve on raw MT, and the subset of improved post-edits that change fluency alone. Test items exclude the document reserved for demonstrations.}
	\label{tab:lfbx-manual-annotation-counts}
\end{table}

\subsection{Propagating labels}
\label{sec:propagating_labels}
Because we did not have the resources to manually annotate all 23 languages, we automatically labeled the remaining 15 languages. We first tested this approach by using Claude Sonnet 4.6 \cite{anthropic_2026_sonnet46} with in-context learning on our manually annotated samples for 7 out of 8 languages and then predicted three-way classification labels (fluency-only, translation adequacy-only, mixed labels) for the held-out language. We then scored the accuracy of these predictions against our annotations and repeated the experiment to get an aggregate performance on all 8 languages. After establishing the workflow and tuning the number of in-context learning samples from the other languages (see Appendix \ref{app:label-prop-detail}), we did the final automatic labeling using Claude Opus 5.5 \citep{anthropic_2026_opus55}. The Claude Opus 5.5 scores for the eight manually annotated languages are presented in Table~\ref{tab:label_propagation-scores-baselines}.

\begin{table}[!ht]
    \centering
    \small
    \setlength{\tabcolsep}{5.5pt}
    \begin{tabular}{@{}lcccccc@{}}
    \toprule
    & \multicolumn{3}{c}{Claude Opus 5.5}
    & \multicolumn{3}{c}{Majority} \\
    \cmidrule(lr){2-4} \cmidrule(lr){5-7}
    Lang. & P & R & F1 & P & R & F1 \\
    \midrule
    CS & 0.864 & 0.739 & 0.796 & 0.506 & 1.000 & 0.672 \\
    DA & 0.745 & 0.844 & 0.792 & 0.450 & 1.000 & 0.621 \\
    DE & 0.925 & 0.581 & 0.714 & 0.777 & 1.000 & 0.875 \\
    EL & 0.949 & 0.526 & 0.677 & 0.383 & 1.000 & 0.554 \\
    FI & 0.641 & 0.735 & 0.684 & 0.488 & 1.000 & 0.656 \\
    IT & 0.867 & 0.879 & 0.873 & 0.594 & 1.000 & 0.745 \\
    SK & 0.458 & 0.800 & 0.583 & 0.165 & 1.000 & 0.284 \\
    SV & 0.984 & 0.706 & 0.822 & 0.859 & 1.000 & 0.924 \\
    \midrule
    Macro & 0.804 & 0.726 & 0.743 & 0.528 & 1.000 & 0.666 \\
    \bottomrule
    \end{tabular}
    \caption{Fluency-only precision (P), recall (R), and F1  by language for Claude Opus 5.5 and the majority baseline. The latter predicts \texttt{fluency\_only} for every held-out language.}
    \label{tab:label_propagation-scores-baselines}
\end{table}

\section{Benchmark design}

Following \citet{gu_olmes_2025}, LFBx consists of two task formulations: continuation-scored cloze for base models and a round-robin pairwise comparison task for IT models. Both tasks are intended to be run as few-shot tasks with five examples. To prevent overlap between examples and test items, we reserved one of the 6 shared documents to draw examples from. This held-out document was chosen so that it removed the fewest number of examples while yielding at least five examples for each language. Because item counts and demonstration eligibility differed between the manually and automatically annotated languages, the held-out documents for them also differ. Table \ref{tab:lfbx-manual-annotation-counts} reports the number of test items for manually annotated languages.

In LFBx, the correct answer is always assumed to be the \textit{PEMT}, although, as discussed in Section \ref{sec:dataset}, the \textit{MT} can be argued to be nearly equal in some cases. Figure \ref{tab:lfbx-finnish-example} displays an example where \textit{ MT} reads naturally in isolation, but the post-edit follows the preceding context more naturally. Section \ref{sec:task-human-review} describes how we checked distractor quality with native human annotations.

\subsection{Synthetic distractors}

Each text unit provides exactly two answer options for tasks: the \textit{MT} and \textit{PEMT}. For automatically annotated languages, these two also lack edit-type labels of our annotation categories. To probe which types of fluency-edits are difficult for models and to increase the number of answer options, we add five LLM-generated distractors per text unit. This increases the number of answer options from two to seven and lowers the random baselines at the item level for both tasks.

These synthetic distractors are generated by perturbing the \textit{PEMT} to obtain plausibly less fluent options. The perturbation methods are based on our annotation guidelines (Section \ref{sec:human-annotation}) and have been categorized into five different types: \textit{agreement}, \textit{inflection / government}, \textit{local phrase reformulation}, \textit{required punctuation}, and \textit{redundant insertion}. As not all edit types are applicable to all text units, some distractor types may occur more than once for each \textit{PEMT}. In most cases, each \textit{PEMT} has one distractor of each type. For generating the distractors, we used GPT-6.1-Sol \citep{openai_2026_gpt61sol} with low reasoning effort. Appendix \ref{app:dist-gen-details} provides generation prompts and illustrative examples (Figure \ref{fig:dist_types}).

\begin{figure}[t]
    \centering
    \small
    \setlength{\tabcolsep}{4pt}
    \begin{tabular}{@{}p{2cm}p{5cm}@{}}
    \toprule
    \textbf{Version} & \textbf{Finnish text} \\
    \midrule
    Context &  annettava yleisölle tietoa direktiivin mukaisista kuluttajien oikeuksista; \\
    \midrule
    MT &  \textbf{otetaan käyttöön} vähintään yksi toimenpide korjausten edistämiseksi; \\
    \addlinespace[4pt]
    Post-edit &  \textbf{toteutettava} vähintään yksi toimenpide, \textbf{jolla} edistetään korjaamista; \\
    \addlinespace[4pt]
    Synthetic \newline distractor & toteutettava vähintään yksi toimenpide, \textbf{joilla} edistetään korjaamista; \\
    \bottomrule
    \end{tabular}
    \caption{Excerpt from a Finnish shared-test item. The preceding context has a list item that requires informing the public of consumer rights. The source text's meaning is ``At least one measure must be implemented to promote repair.'' The post-edit follows the list's construction. Raw MT uses a finite passive, and the synthetic \textit{agreement} distractor uses the plural form of ``by which'' after singular ``one measure.''}
    \label{tab:lfbx-finnish-example}
\end{figure}

\subsection{Cloze task}

In cloze, the model separately scores each of the seven candidate continuations given up to two preceding sentences. To account for potential bias induced by differing lengths of the candidates, the winner is chosen to be the candidate that has the highest log-likelihood per character. Accuracy in the cloze task is the proportion of questions for which gold is chosen as the winner ($acc\_norm$), which means that the uniform-guess baseline is $1/7$.

\subsection{Pairwise task}

The pairwise task uses the same preceding context and seven candidates as the cloze task. Each prompt presents two candidates, labeled A and B, and asks the model which one makes the passage read more fluently. To mitigate position bias \citep{wang_2024_large}, we present each of the 21 pairs in both orders, giving 42 prompts per text unit. For each pair, we compute the difference between the candidate-matched A and B answer-token log-likelihoods in both orders and average the differences. The sign of the margin determines the winner, with 0 resulting in a tie. For closed-models with no access to log-likelihoods, agreement over both orders gives a win, and disagreement gives a tie.

We aggregate pairwise comparisons using Copeland's method \citep{saari_1996_copeland}, awarding each candidate one point per win and half a point per tie. The model receives full credit if the \textit{PEMT} is ranked the highest. If $k$ candidates share the highest score, the model receives $1/k$ credit if the \textit{PEMT} is among them. Other scenarios result in zero credit. Item-level accuracy ($item\_copeland\_acc$) is the mean of these credits. In other words, a score of $0.5$ means that the model would select the PEMT on $50\%$ of text units if ties for first place are expected to be random. Thus, under symmetric random pairwise preference, the item-level random baseline has an expected value of $1/7$.

\section{Experimental setup}

We evaluate a diverse suite of LLMs on LFBx. For our main comparison, we have chosen eight open-weight models in the 7-9B parameter range, as there were multiple candidates for multilingual models. We also test performance on larger models in the 12-35B range to see if more capable models score higher in the LFBx tasks. To test the applicability of the two different tasks, we evaluate both the cloze and pairwise tasks on base models and their IT counterparts. For a commercial API reference, we evaluate Claude Haiku 5.5 \citep{anthropic_2026_haiku55} on the pairwise task. The full list of models is given in Table \ref{tab:lfbx-models}.

\begin{table}[t]
	\centering
	\small
	\setlength{\tabcolsep}{4pt}
	\begin{tabular}{@{}llc@{}}
	\toprule
	Model & Language focus & IT tested \\
	\midrule
	Apertus 1.5 8B & Multilingual & Yes \\
	EuroLLM 1.5 9B & Multilingual & -- \\
	Llama 3.1 8B & Multilingual & Yes \\
	Marin 8B & English-focused & Yes \\
	Ministral 3 8B & Multilingual & Yes \\
	Olmo 3 7B & English-focused & Yes \\
	Prelude 9B & Multilingual & -- \\
	Qwen3.5 9B & Multilingual & Yes \\
	\midrule
	EuroLLM 22B & Multilingual & Yes \\
	Gemma 4 12B & Multilingual & Yes \\
	Qwen3.5 35B-A3B & Multilingual & Yes \\
    \midrule
    Claude Haiku 5.5 & Multilingual & Yes$^\dagger$ \\
	\bottomrule
	\end{tabular}
	\caption{Models in the main comparison, grouped by parameter count (7--9B and 12--35B). We test a base checkpoint for every row and an instruction-tuned (IT) counterpart where indicated. $^\dagger$Claude Haiku 5.5 (snapshot: claude-haiku-5-5) is run through a commercial API, so we only evaluate it on the pairwise task as an IT model. References for the models: Apertus 1.5 \citep{apertus_2026}, EuroLLM \& EuroLLM 1.5 \citep{ramos_2026_eurollm22btechnicalreport}, Llama 3 \citep{grattafiori_2024_llama3}, Marin \citep{hall_2025_marin8b}, Ministral \citep{liu_2026_ministral3}, OLMo 3 \citep{olmo_2025_olmo3}, Prelude \citep{openeurollm_2026_prelude9b}, Qwen3.5 \citep{qwen3.5}, Gemma 4 \citep{gemmateam_2026_gemma4}, and Claude Haiku 5.5 \citep{anthropic_2026_haiku55}.}
	\label{tab:lfbx-models}
\end{table}

In addition, we examine whether pretraining on machine-translated text affects sensitivity to contextual fluency. We compare published monolingual base models trained on MultiSynt/MT \citep{idahl_2026_multisynt} and HPLT 2.0 \citep{burchell_2025_expanded} for 11 LFBx languages. The models are matched at 2.15B parameters and trained on 100B tokens \citep{idahl_2026_multisynt, openeurollm_2025_hpltmodels}. MultiSynt-trained models use machine translated variants of the Nemotron-CC dataset \citep{su_2025_nemotron}, while HPLT-trained models use cleaned web text.

We ran the evaluations for open-weights models with OpenEuroLLM Eval\footnote{\url{https://github.com/OpenEuroLLM/oellm-eval}}, using the LM Evaluation Harness backend \citep{gao_2021_lmevalharness}. For the IT models, we supplied the pairwise task using the model's native chat template such that the whole prompt was included in the user message. For cloze, no such template was supplied. Base models always received the task as a raw prompt. For all open-weights models, thinking was disabled.

\subsection{Human review of the tasks}
\label{sec:task-human-review}
We establish a human upper bound for the task for a subset of the languages. We recruit native-speaking volunteers that are naïve to the task material. This is not a controlled experiment due to the limited number of participants and the only information we record is whether they are native speakers. We present them with a binary task of up to 250 samples from the test split. Like with the models, we only present the testers with one distractor per post-edited gold, because the distractors are generated from the gold PEMT and showing more than one per gold will make it guessable which is the gold (the one differing by one edit from the rest). We therefore balance the distractor types including the machine-translated version for each language and ask the testers to select the more fluent option with no middle category. They have the option to skip a question in case they find it ambiguous, such skips are counted and will elicit a wrong answer.

\section{Results}

The evaluation results for all models in Table \ref{tab:lfbx-models} are shown in Table \ref{tab:lfbx-base-combined}. 

\begin{table*}[t]
    \centering
    \small
    \setlength{\tabcolsep}{3pt}
    \begin{tabular*}{\textwidth}{@{\extracolsep{\fill}}lrrrrrrrrrrrr@{}}
        \toprule
         & \multicolumn{6}{c}{\textbf{Cloze (base)}} & \multicolumn{6}{c}{\textbf{Pairwise (IT)}} \\
        \cmidrule(lr){2-7}\cmidrule(lr){8-13}
         & \multicolumn{2}{c}{Manual (8)} & \multicolumn{2}{c}{Automatic (15)} & \multicolumn{2}{c}{All shared (23)} & \multicolumn{2}{c}{Manual (8)} & \multicolumn{2}{c}{Automatic (15)} & \multicolumn{2}{c}{All shared (23)} \\
        \cmidrule(lr){2-3}\cmidrule(lr){4-5}\cmidrule(lr){6-7}\cmidrule(lr){8-9}\cmidrule(lr){10-11}\cmidrule(lr){12-13}
        Model & Macro & Wtd. & Macro & Wtd. & Macro & Wtd. & Macro & Wtd. & Macro & Wtd. & Macro & Wtd. \\
        \midrule
        Prelude 9B main & \textbf{45.9} & \textbf{46.7} & \textbf{58.4} & \textbf{58.3} & \textbf{54.0} & \textbf{54.2} & -- & -- & -- & -- & -- & -- \\
        EuroLLM 1.5 9B & 45.3 & 46.0 & 53.0 & 53.4 & 50.3 & 50.8 & -- & -- & -- & -- & -- & -- \\
        Qwen3.5 9B & 44.5 & 44.8 & 50.8 & 51.6 & 48.6 & 49.2 & \textbf{50.0} & \textbf{50.7} & \textbf{51.6} & \textbf{53.0} & \textbf{51.0} & \textbf{52.2} \\
        Ministral 3 8B & 36.6 & 37.7 & 39.9 & 41.3 & 38.8 & 40.0 & 32.6 & 33.1 & 36.5 & 36.7 & 35.2 & 35.5 \\
        Apertus 1.5 8B & 35.8 & 36.7 & 42.6 & 43.3 & 40.3 & 41.0 & 39.7 & 39.2 & 35.5 & 35.6 & 37.0 & 36.9 \\
        Llama 3.1 8B & 34.3 & 35.4 & 37.2 & 38.5 & 36.2 & 37.4 & 20.9 & 22.2 & 19.2 & 20.0 & 19.8 & 20.8 \\
        Marin 8B & 27.7 & 29.7 & 27.0 & 29.0 & 27.3 & 29.2 & 2.2 & 2.4 & 3.4 & 3.7 & 3.0 & 3.2 \\
        Olmo 3 7B & 25.7 & 27.4 & 27.0 & 28.4 & 26.6 & 28.0 & 6.5 & 6.5 & 9.7 & 10.3 & 8.5 & 9.0 \\
        \midrule
        EuroLLM 22B & \textbf{50.4} & \textbf{50.0} & \textbf{58.7} & \textbf{58.9} & \textbf{55.8} & \textbf{55.7} & 22.0 & 21.7 & 26.1 & 26.6 & 24.7 & 24.9 \\
        Qwen3.5 35B-A3B & 48.2 & 48.4 & 56.8 & 57.4 & 53.8 & 54.2 & \textbf{59.6} & \textbf{59.1} & \textbf{64.5} & \textbf{65.1} & \textbf{62.8} & \textbf{62.9} \\
        Gemma 4 12B & 44.1 & 45.4 & 52.3 & 53.0 & 49.5 & 50.3 & 52.7 & 52.6 & 57.5 & 59.1 & 55.8 & 56.8 \\
        \midrule
        Claude Haiku 5.5$^\dagger$ & -- & -- & -- & -- & -- & -- & 67.9 & 67.3 & 73.9 & 74.2 & 71.8 & 71.7 \\
        \midrule
        \textit{Always choose shortest} & 9.0 & 8.7 & 10.3 & 9.7 & 9.8 & 9.3 & 9.0 & 8.7 & 10.3 & 9.7 & 9.8 & 9.3 \\
        \textit{Always choose longest} & 0.0 & 0.0 & 0.0 & 0.0 & 0.0 & 0.0 & 0.0 & 0.0 & 0.0 & 0.0 & 0.0 & 0.0 \\
        \textit{Uniform guess} & 14.3 & 14.3 & 14.3 & 14.3 & 14.3 & 14.3 & 14.3 & 14.3 & 14.3 & 14.3 & 14.3 & 14.3 \\
        \bottomrule
    \end{tabular*}
    \caption{Five-shot accuracy (\%) on the LFBx shared test. Cloze uses character-normalized log-likelihood (\texttt{acc\_norm}). Pairwise reports item-level Copeland accuracy (\texttt{item\_copeland\_acc}). Macro weights languages equally. Wtd. weights items equally. Length baselines use character counts and share credit across equal extremes. Uniform guess has expected item accuracy $1/7$. Bold marks column leaders within each size group. Dashes mark missing IT checkpoints. $^\dagger$Zero-shot, generative A/B answers with extended thinking enabled; not directly comparable to the five-shot, log-likelihood-scored open models.
See Appendix \ref{app:per-lan-results} for full results, including per-language scores.}
    \label{tab:lfbx-base-combined}
\end{table*}

\subsection{Performance on the cloze task}

The evaluated model suite shows how similarly sized models differ in performance. For the 7-9B models, Prelude 9B leads with $54.2\%$ weighted cloze accuracy across all 23 languages. Prelude is also competitive with larger base models, as Qwen3.5-35B also scored $54.2$ while EuroLLM 22B leads all models with $55.7\%$ weighted accuracy across all languages. 

Our results indicate that multilinguality benefits performance in LFBx's cloze task. The English-focused models in Olmo3 7B and Marin 8B struggle compared to the other models. Despite this, their performance still exceeds the length-based and random baselines. Focus on European languages during pretraining also seems beneficial, as Prelude and EuroLLM models show strong performance.

Weighted cloze accuracy is higher on the automatically annotated languages for 10 out of 11 base models. This number is slightly reduced when differences in source documents were taken into account and when French and Spanish results were excluded from the automatically annotated languages (Appendix \ref{app:lfbx-cloze-cohorts}). Thus, the difference might reflect how well pretraining covers the languages in the two sets or how distinct the items selected by Claude Opus 5.5 are in comparison to the ones by human annotators.

\begin{table*}
    \centering
    \small
    \setlength{\tabcolsep}{1pt}
    \begin{tabular*}{\textwidth}{@{\extracolsep{\fill}}lrrrrrr@{\hspace{5pt}}rrrrrr@{}}
    \toprule
     & \multicolumn{6}{c}{\textbf{Cloze (base)}} & \multicolumn{6}{c}{\textbf{Pairwise (IT)}} \\
    \cmidrule(lr){2-7}\cmidrule(lr){8-13}
    Model & \shortstack{Agree-\\ment} & \shortstack{Inflect./\\gov.} & \shortstack{Local\\reform.} & \shortstack{Punctu-\\ation} & \shortstack{Redund.\\insert.} & \shortstack{Raw\\MT} & \shortstack{Agree-\\ment} & \shortstack{Inflect./\\gov.} & \shortstack{Local\\reform.} & \shortstack{Punctu-\\ation} & \shortstack{Redund.\\insert.} & \shortstack{Raw\\MT} \\
    \midrule
    Prelude 9B main & 0.4 & 0.4 & \textbf{19.1} & 2.0 & 15.6 & 38.2 & -- & -- & -- & -- & -- & -- \\
    EuroLLM 1.5 9B & 0.7 & 0.3 & \textbf{19.5} & 2.0 & 15.5 & 39.4 & -- & -- & -- & -- & -- & -- \\
    Qwen3.5 9B & 0.7 & 0.8 & \textbf{23.4} & 1.6 & 18.6 & 37.4 & 5.5 & 3.3 & 9.4 & 3.2 & \textbf{11.2} & 32.3 \\
    Ministral 3 8B & 1.2 & 0.4 & \textbf{30.2} & 3.8 & 26.2 & 39.2 & 16.0 & 6.6 & 17.8 & 9.7 & \textbf{24.0} & 37.9 \\
    Apertus 1.5 8B & 1.0 & 0.4 & \textbf{29.2} & 3.6 & 26.9 & 40.0 & 6.1 & 4.1 & 13.1 & 7.7 & \textbf{17.4} & 43.5 \\
    Llama 3.1 8B & 1.6 & 1.4 & \textbf{32.3} & 3.5 & 29.0 & 38.0 & \textbf{41.6} & 22.0 & 21.7 & 15.4 & 29.3 & 37.8 \\
    Marin 8B & 6.3 & 3.5 & \textbf{36.3} & 4.4 & 33.1 & 41.2 & 36.7 & 38.3 & 59.8 & 35.1 & \textbf{83.2} & 42.4 \\
    Olmo 3 7B & 5.4 & 3.5 & \textbf{42.2} & 5.6 & 36.2 & 40.9 & 43.0 & 32.3 & 50.7 & 22.6 & \textbf{57.0} & 45.2 \\
    \midrule
    EuroLLM 22B & 0.2 & 0.1 & \textbf{16.6} & 1.8 & 13.0 & 36.9 & 29.0 & 17.3 & 13.4 & 16.2 & \textbf{43.9} & 37.9 \\
    Qwen3.5 35B-A3B & 0.8 & 0.2 & \textbf{19.7} & 1.8 & 15.0 & 36.1 & 1.5 & 1.6 & 3.3 & 1.4 & \textbf{3.6} & 34.4 \\
    Gemma 4 12B & 2.0 & 0.8 & \textbf{20.8} & 3.4 & 16.3 & 37.2 & 4.4 & 4.1 & 4.3 & 2.0 & \textbf{5.1} & 38.9 \\
    \midrule
    Claude Haiku 5.5$^\dagger$ & -- & -- & -- & -- & -- & -- & 0.8 & 1.1 & \textbf{4.9} & 2.1 & 3.9 & 33.4 \\
    \bottomrule
    \end{tabular*}
    \caption{Rate (\%) at which each distractor type beats the post-edit on the manual shared test (1,633 items). Cloze compares character-normalized log-likelihoods. Pairwise combines both A/B orders. Ties receive half credit. We average repeated distractors of a type within each item and then across items containing that type. Bold marks the hardest synthetic type for each model and task. $^\dagger$Zero-shot, generative A/B answers with extended thinking enabled; not directly comparable to the five-shot, log-likelihood-scored open models.}
    \label{tab:lfbx-distractor-difficulty}
\end{table*}

\subsection{Performance on the pairwise task}

In the pairwise task, Haiku 5.5 is the best scoring model, with a weighted item-level Copeland accuracy of $71.7\%$ across all languages. The strongest open-weights model is clearly Qwen3.5-35B ($62.9\%$). Surprisingly, EuroLLM 22B performs quite poorly ($24.9\%$), being beaten by three different models in the 7-9B parameter range. Llama 3.1 also performs poorly, but still maintains an accuracy above chance. In general, the results show how the different task format changes the rankings when run for IT models.

The two English-focused models Olmo3 and Marin are the worst-performing models ($9.0\%$ and $3.2\%$ respectively), just as in the cloze task. However, both have accuracy below random chance. To account for a potential effect from using the native chat template for each model, we tested the effects of running evaluations with plain prompts. EuroLLM's score decreased, while Olmo3 and Marin still scored below random chance (Appendix \ref{app:chat-template-ablation}). This suggests that these models, especially Marin, systematically prefer the distractors over the PEMT.
 
\subsection{Distractor quality analysis}

We analyzed all model predictions for the manually annotated languages to determine the effectiveness of the different distractor types (Table \ref{tab:lfbx-distractor-difficulty}). For cloze, we calculated how often the model scored a distractor higher than the PEMT for each text unit. For pairwise, we measured how often the distractor option beat the PEMT after taking into account both A/B orders.

In the cloze task, we can clearly see that the distractor types that likely introduce a grammatical mistake (\textit{agreement}, \textit{inflection / government}, and \textit{punctuation}) rarely confuse models.  However, all models are at least somewhat susceptible to \textit{local reformulation} and \textit{redundant insertion}, with weaker models struggling in particular. Regardless of model size or overall performance, \textit{Raw MT} remains constantly challenging for all models, being scored higher than the PEMT in $\approx36-41\%$ of text units.

Although the results for the pairwise task analysis are different, \textit{Raw MT} remains similarly challenging for all models. Only the two Qwen models and Haiku 5.5 have MT preference over PEMT less than $35\%$, with all other models being in the $\approx38-45\%$ range. This means that for both tasks, most of the improvement for stronger models comes from not being fooled by synthetic distractors. This is exemplified by Qwen3.5-35B, for which none of the synthetic distractor types is preferred over PEMT in more than $3.6\%$ of text units. This lends credence to the synthetic distractors being genuinely disfluent and solvable to the models.

*HERE CONNECT TO HUMAN PERFORMANCE FOR Raw MT VS PEMT*

Table \ref{tab:lfbx-distractor-difficulty} reveals that a large part of why Olmo3 and Marin perform below random chance, is that they systematically prefer \textit{local reformulation} and \textit{redundant insertion} distractors over the PEMT. The relatively poorly performing EuroLLM 22B also struggles with \textit{redundant insertion}. What separates these distractor types from others is that, unlike others, they are, on average, over 21 characters longer than the PEMT (Figure \ref{fig:lfbx-manual-distractor-length}). Especially for Olmo3 and Marin, it seems that these English-focused models prefer longer answer options, explaining at least partly the extremely poor results.

\subsection{Effect of machine-translated training data}

Models trained only on machine-translated data perform worse than models trained on web data (Table \ref{tab:lfbx-monolingual-cloze}). Using the item-weighted scores over 11 languages, models trained on MultiSynt are 11.7 pp behind models trained on HPLT 2.0 ($36.4\%$ vs. $48.0\%$, respectively). HPLT-trained models lead in nine languages, with a tie in Romanian and being beaten by one item in Polish. LFBx adds a targeted fluency comparison to the results of \citet{idahl_2026_multisynt}, who found that MultiSynt-trained models were found to trail HPLT-trained models on evaluations sensitive to fluency or idiomaticity.

\begin{table}[ht]
    \centering
    \small
    \setlength{\tabcolsep}{3pt}
    \begin{tabular}{@{}llrrrr@{}}
    \toprule
    Language & Annotation & Items & MultiSynt & HPLT & $\Delta$ (pp) \\
    \midrule
    Danish & Manual & 124 & 25.0 & 33.1 & +8.1 \\
    German & Manual & 316 & 27.5 & 37.3 & +9.8 \\
    Finnish & Manual & 223 & 32.7 & 39.0 & +6.3 \\
    Italian & Manual & 264 & 34.8 & 57.2 & +22.3 \\
    Swedish & Manual & 302 & 29.1 & 36.4 & +7.3 \\
    \midrule
    Spanish & Auto & 301 & 43.9 & 56.5 & +12.6 \\
    French & Auto & 314 & 36.0 & 62.1 & +26.1 \\
    Dutch & Auto & 199 & 33.2 & 41.7 & +8.5 \\
    Polish & Auto & 289 & 48.8 & 48.4 & -0.3 \\
    Portuguese & Auto & 234 & 39.3 & 56.0 & +16.7 \\
    Romanian & Auto & 102 & 53.9 & 53.9 & +0.0 \\
    \midrule
    \textit{Macro} & Combined & 2668 & 36.8 & 47.4 & +10.7 \\
    \textit{Weighted} & Combined & 2668 & 36.4 & 48.0 & +11.7 \\
    \bottomrule
    \end{tabular}
    \caption{Character-normalized cloze accuracy (\%) for paired monolingual base checkpoints on the five-shot LFBx shared test. Compared models have 2.15B parameters and were trained on 100B tokens of either MultiSynt or HPLT 2.0 data. $\Delta$ is HPLT 2.0 minus MultiSynt in percentage points. Macro weights languages equally. Weighted weights test items equally.}
    \label{tab:lfbx-monolingual-cloze}
\end{table}

For LFBx, the difference between models can be largely explained by MultiSynt trained models scoring \textit{Raw MT} first in $43.3\%$ of text units. This number is nearly $15$pp lower for HPLT trained models ($28.5\%$). In 392 cases where only the HPLT model selects the \textit{PEMT}, its MultiSynt counterpart selects \textit{Raw MT}. In contrast, the reverse occurs only 67 times. This asymmetry points to the MultiSynt models being less receptive to disfluencies in \textit{raw MT}. One possible explanation is that models trained on machine-translated texts react less to translationese \citep{volansky_2015_translationese}. However, identifying the specific text features would require further analysis.

\subsection{Effect of the PEMT version likely being in the model's training data}

Since the underlying corpus LFBx is based on consists of publicly released documents, it is possible that models could have seen the PEMT versions during training. To test that performance on the benchmark is not tied to being trained on the PEMT source documents, we tracked the performance of Prelude during its pretraining process. The pretraining data for Prelude was decontaminated against the source documents of LFBx.

\begin{figure}[ht]
    \centering
    \includegraphics[width=\linewidth]{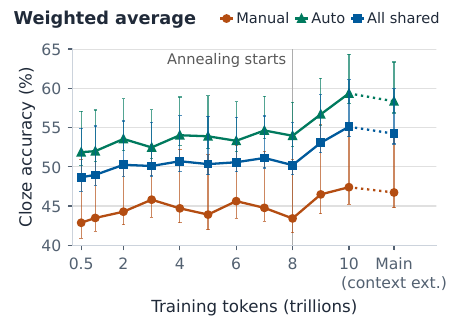}
    \caption{Results for Prelude 9B checkpoints on the cloze task. First evaluated checkpoint is after 0.5T training tokens, with a checkpoint evaluated every 1T training tokens after 1T. The final evaluated checkpoint is the context-extended main checkpoint. The whiskers show the score-range obtained by omitting the results of one test source document at a time.}
    \label{fig:prelude-checkpoints}
\end{figure}

Figure \ref{fig:prelude-checkpoints} shows that accuracy generally increased over course of training. From 0.5T to 10T training tokens, weighted cloze accuracy across all languages increases by $6.4$ percentage points. 

Prelude's context-extended main checkpoint scored $54.2\%$, making it one of the best performing models in the cloze task. This shows that strong benchmark performance can be achieved when pretraining data is decontaminated. Additionally, despite the potential of seeing the source documents during training, neither of the tasks were trivial for any model (Table \ref{tab:lfbx-base-combined}).

\section{Conclusion}

In this study, we have introduced the fluency-focused LFBx benchmark, covering 23 European languages. We have described its development process, starting from a linguistically motivated definition of fluency. Using this definition, we created a manual annotation scheme to distinguish professional post-edits of machine translations that only affect text fluency. Our results show that LFBx with its two tasks can be used to differentiate language models in terms of their sensitivity to local disfluencies. The cloze task can be used to assess base models, while the pairwise task effectively differentiates instruction-tuned models. 

Using synthetic distractors and differing distractor types can provide valuable insight into particular shortfalls of models. All models struggled with the original \textit{MT}, while specific synthetic distractors proved difficult for different models. In the cloze task, even the smaller models were rarely distracted by perturbations affecting grammar. However, some models struggled with \textit{local reformulation} and \textit{redundant insertion} to varying degrees. This was also the case in the pairwise task, where \textit{redundant insertion} in particular often confused models. Our results show the usefulness of synthetic distractors, and motivate future studies for finding grammatical but fluency-degrading edit types. From comparing size-matched models trained on either machine-translated or cleaned web data, our results indicate that pretraining on synthetic machine-translated data might make models less sensitive to contextual fluency edits.



\section*{Limitations}

\textbf{Underlying dataset}

LFBx draws on EU legal summaries produced by one translation workflow by Lingsoft. The work has taken place over the course of nearly a decade (2016-2025), during which time machine translation systems have grown by leaps and bounds. We do not have information on Lingsoft's internal MT system, nor which version was used for each document and for each language during the course of the translation project. This limits replication of the raw translations and their error profiles, which are likely to differ between languages, as well as between documents within languages. Especially since the results reported in this paper focus on test items from 6 source documents, performance might differ for different editing workflows. Additionally, all source documents represent the same register (EU legal summaries), so performance may differ in other genres.

\noindent\textbf{Manual annotation scheme categories}

We acknowledge that the boundaries between some annotation categories are not always clear-cut and that certain edits may fall under more than one category. Such overlaps are difficult to avoid because linguistic phenomena are often interconnected and cannot always be divided unambiguously to mutually exclusive categories. In particular, the category of \textit{reformulation} could be assigned alongside other categories when a text unit contained both a specific type of fluency-related change and a lexical or phrasal reformulation. At the same time, not all edit types are equally likely to occur. The nature and frequency of post-editing changes may vary depending on the individual post-editor, as each brings their own linguistic preferences, professional experience, and editing strategies to the task. Furthermore, the typological and structural characteristics of individual target languages can influence which types of edits are required more or less frequently. Finally, the quality of the raw MT output varied across target languages, with some languages receiving higher-quality translations than others, which has also affected the number and types of changes introduced during post-editing.

\noindent\textbf{Filtering out edits affecting adequacy}

We used our annotation to subset the data on text unit level, using text units that only have fluency annotations. We acknowledge that this might bias the data because translation adequacy errors may occur in a systematically specific type of text, depending on the machine translation model used for each language. E.g., if a model for language x struggles with translation of specific nouns or verbs or even syntactic phenomena. Filtering out any text unit with translation adequacy errors may have biased the data by not representing these. However, we decided to prioritize having a clean sample of fluency-only edits as the main objective.

\noindent\textbf{Automatically propagated labels}

Validation on the manually annotated languages showed that label-propagation precision and recall with Claude Opus 5.5 varied across languages. Coupled with the observation that models received higher scores on the automatically annotated languages, there is some uncertainty about the quality of automatically annotated items and how this affects task difficulty.

\noindent\textbf{Using synthetic distractors derived from a single source}

A single model generated all synthetic distractors from just the post-edits. Shared wording, systematic length differences, or other artifacts can provide a signal outside the intended fluency-altering edits. Additionally, the used five perturbation types cover only some forms of naturally occurring disfluency.

\noindent\textbf{Limited human testing of the benchmark tasks}
*add these once we have the annotations finished*




\section*{Acknowledgments}

This work is supported by high-quality segmented data derived from the professional translation and post-editing projects by Lingsoft under `Summaries of EU Legislation' (2016–2025). Original editorial content ©European Union, re-used via the Publications Office of the European Union under the terms of the Creative Commons Attribution 4.0 International (CC-BY 4.0) license. Proprietary triple-stage alignment and raw MT layers are provided by Lingsoft. We gratefully acknowledge CSC– IT Center for Science Ltd. for providing computational resources.


\bibliography{sources}

\appendix

\section{Human annotation details}
\label{app:h-annotation-details}

The definitions for the nine main categories used in our manual annotation scheme are given in Figure \ref{fig:fluency-cat}.

\begin{figure}[!ht]
    \centering
    \begin{minipage}{\columnwidth}
        \hrule
        \smallskip
        \renewcommand{\arraystretch}{1.05}
        \begin{tabular}{@{}p{\dimexpr\linewidth-1.3em\relax}@{}}
            \textbf{Style}: \\
            Changes improving stylistic appropriateness, particularly register and the choice of expressions associated with different stylistic levels. \\ 
            \textbf{Inconsistency}: \\
            Changes resolving inconsistent usage of linguistic elements or conventions within a text unit, including pronouns, articles, and abbreviations. \\ 
            \textbf{Spelling}: \\
            Corrections of orthographic errors, including misspellings, diacritics, and capitalization. \\
            \textbf{Mechanical}: \\
            Corrections of mechanical or typographical errors, such as unintended word duplication, incorrect word boundaries, unmatched quotation marks or brackets, and invalid characters. \\
            \textbf{Punctuation}: \\
            Corrections involving punctuation marks and their syntactic functions. \\
            \textbf{Grammar}: \\ 
            Changes correcting grammatical phenomena, divided into \textit{morphology}, \textit{agreement}, \textit{word order}, \textit{collocations}, and \textit{other grammar}. \\
            \textbf{Locale violation}: \\ 
            Changes ensuring compliance with target-language or target-locale conventions, including date and time formats, measurements, number formats, and quotation mark conventions. \\
            \textbf{Reformulation}: \\ 
            Lexical or phrasal substitutions improving naturalness or fluency without correcting a semantic discrepancy. \\
            \textbf{Insertion / deletion}: \\ 
            Addition or removal of linguistic material to improve fluency without altering the meaning of the text.
        \end{tabular}

        \smallskip
        \hrule
    \end{minipage}
    \caption{Our fluency edit categories. More detailed descriptions of the \textbf{Grammar} sub-categories are in Appendix \ref{app:h-annotation-details}.}
    \label{fig:fluency-cat}
\end{figure}

Additionally, we split \textbf{Grammar} into five subcategories. (1) \textit{morphology} (changes involving morphological forms or grammatical categories, including declension, conjugation, degree, tense, mood, aspect, and article forms), (2) \textit{agreement} (corrections of grammatical agreement between linguistic elements, such as subject-verb or noun-adjective agreement), (3) \textit{word order} (changes correcting non-idiomatic or grammatically inappropriate ordering of sentence constituents), (4) \textit{collocations} (corrections involving conventional combinations of lexical items, including inappropriate prepositions or lexical co-occurrences), (5) \textit{other grammar} (corrections of grammatical phenomena not covered by the preceding subcategories, such as inappropriate negation constructions).

\section{Information on the dataset}
\label{app:ds-numbers}

Table~\ref{tab:lfbx-corpus-original-counts} reports document and text-unit counts in the Lingsoft-EU Summaries PEMT Corpus before preprocessing. Table~\ref{tab:lfbx-source-split-counts} gives the corresponding source counts by split after deduplication. Table~\ref{tab:lfbx-released-test-counts} gives the number of test items after selecting fluency-only edits and reserving few-shot examples. The shared and broad tests contain 4,595 and 14,675 items, respectively.

\begin{table}
    \centering
    \small
    \setlength{\tabcolsep}{4pt}
    \begin{tabular}{@{}lrr@{}}
    \toprule
    Language & Documents & Text units \\
    \midrule
    BG & 205 & 11,295 \\
    CS & 223 & 12,817 \\
    DA & 281 & 14,461 \\
    DE & 394 & 22,087 \\
    EL & 349 & 20,051 \\
    ES & 527 & 33,330 \\
    ET & 411 & 24,224 \\
    FI & 837 & 51,595 \\
    FR & 436 & 25,597 \\
    GA & 359 & 20,234 \\
    HR & 293 & 16,405 \\
    HU & 384 & 21,853 \\
    IT & 522 & 28,948 \\
    LT & 432 & 24,055 \\
    LV & 301 & 17,968 \\
    MT & 331 & 19,865 \\
    NL & 475 & 29,468 \\
    PL & 279 & 15,104 \\
    PT & 489 & 26,669 \\
    RO & 143 & 8,085 \\
    SK & 367 & 21,701 \\
    SL & 111 & 5,814 \\
    SV & 806 & 44,608 \\
    \midrule
    Total & 8,955 & 516,234 \\
    \bottomrule
    \end{tabular}
    \caption{Lingsoft-EU Summaries PEMT Corpus counts before preprocessing.}
    \label{tab:lfbx-corpus-original-counts}
\end{table}

\begin{table*}
    \centering
    \small
    \setlength{\tabcolsep}{4pt}
    \begin{tabular}{@{}lrrrrrr@{}}
    \toprule
    Language & Train D & Train TU & Shared D & Shared TU & Broad D & Broad TU \\
    \midrule
    BG & 198 & 9,605 & 6 & 576 & 199 & 1,089 \\
    CS & 214 & 11,055 & 6 & 488 & 216 & 1,260 \\
    DA & 274 & 12,478 & 6 & 542 & 270 & 1,415 \\
    DE & 388 & 19,042 & 6 & 627 & 367 & 2,272 \\
    EL & 343 & 17,441 & 6 & 587 & 321 & 1,982 \\
    ES & 521 & 29,198 & 6 & 675 & 507 & 3,303 \\
    ET & 404 & 20,975 & 6 & 631 & 388 & 2,430 \\
    FI & 831 & 45,653 & 6 & 643 & 813 & 5,072 \\
    FR & 430 & 22,329 & 6 & 673 & 411 & 2,481 \\
    GA & 353 & 17,634 & 6 & 561 & 344 & 2,007 \\
    HR & 285 & 14,178 & 6 & 563 & 284 & 1,610 \\
    HU & 377 & 19,242 & 6 & 414 & 360 & 2,169 \\
    IT & 514 & 25,293 & 6 & 623 & 492 & 2,923 \\
    LT & 425 & 20,887 & 6 & 674 & 413 & 2,427 \\
    LV & 295 & 15,553 & 6 & 623 & 281 & 1,770 \\
    MT & 325 & 17,264 & 6 & 583 & 315 & 1,961 \\
    NL & 469 & 25,620 & 6 & 624 & 459 & 3,057 \\
    PL & 273 & 12,962 & 6 & 598 & 271 & 1,474 \\
    PT & 481 & 23,371 & 6 & 625 & 459 & 2,596 \\
    RO & 136 & 6,917 & 6 & 385 & 135 & 781 \\
    SK & 361 & 18,710 & 6 & 621 & 346 & 2,208 \\
    SL & 100 & 4,835 & 6 & 433 & 105 & 544 \\
    SV & 796 & 39,416 & 6 & 649 & 783 & 4,379 \\
    \midrule
    Total & 8,793 & 449,658 & 138 & 13,418 & 8,539 & 51,210 \\
    \bottomrule
    \end{tabular}
    \caption{Source counts by split after deduplication. D denotes documents and TU denotes text units. Document totals sum language-specific counts.}
    \label{tab:lfbx-source-split-counts}
\end{table*}

\begin{table}[t]
    \centering
    \small
    \setlength{\tabcolsep}{4pt}
    \begin{tabular}{@{}llrr@{}}
    \toprule
    Language & Annotation & Shared & Broad \\
    \midrule
    BG & Automatic & 161 & 290 \\
    CS & Manual & 158 & 312 \\
    DA & Manual & 124 & 486 \\
    DE & Manual & 316 & 699 \\
    EL & Manual & 184 & 264 \\
    ES & Automatic & 301 & 1,189 \\
    ET & Automatic & 196 & 498 \\
    FI & Manual & 223 & 1,583 \\
    FR & Automatic & 314 & 1,040 \\
    GA & Automatic & 145 & 299 \\
    HR & Automatic & 227 & 532 \\
    HU & Automatic & 119 & 358 \\
    IT & Manual & 264 & 1,257 \\
    LT & Automatic & 192 & 589 \\
    LV & Automatic & 141 & 365 \\
    MT & Automatic & 223 & 600 \\
    NL & Automatic & 199 & 710 \\
    PL & Automatic & 289 & 372 \\
    PT & Automatic & 234 & 810 \\
    RO & Automatic & 102 & 267 \\
    SK & Manual & 62 & 383 \\
    SL & Automatic & 119 & 144 \\
    SV & Manual & 302 & 1,628 \\
    \midrule
    Total &  & 4,595 & 14,675 \\
    \bottomrule
    \end{tabular}
    \caption{Released evaluation items after holding out demonstrations. The broad split uses automatic labels for all 23 languages.}
    \label{tab:lfbx-released-test-counts}
\end{table}

\subsection{Label propagation details}
\label{app:label-prop-detail}

For hyperparameter optimization, we tuned the number of $k$ in-context samples using Claude Sonnet 4.6 in the range $0-200$. We found that $k=90$ gives the highest F1 for the fluency-only class, with samples from all languages except the held-out-language using six languages (CS, DA, DE, EL, FI, IT).

We set the temperature to 0.0 for the entire label propagation experiment. We acknowledge that the performance differs across languages, especially for low-resource languages, but we do have lower-resourced languages among the hand-annotated to estimate the quality, namely Finnish, Greek, Slovak, and Czech.

\textbf{Further analysis of the automatically annotated fluency labels}

\begin{figure*}[t]
  \centering
  \includegraphics[width=\textwidth]{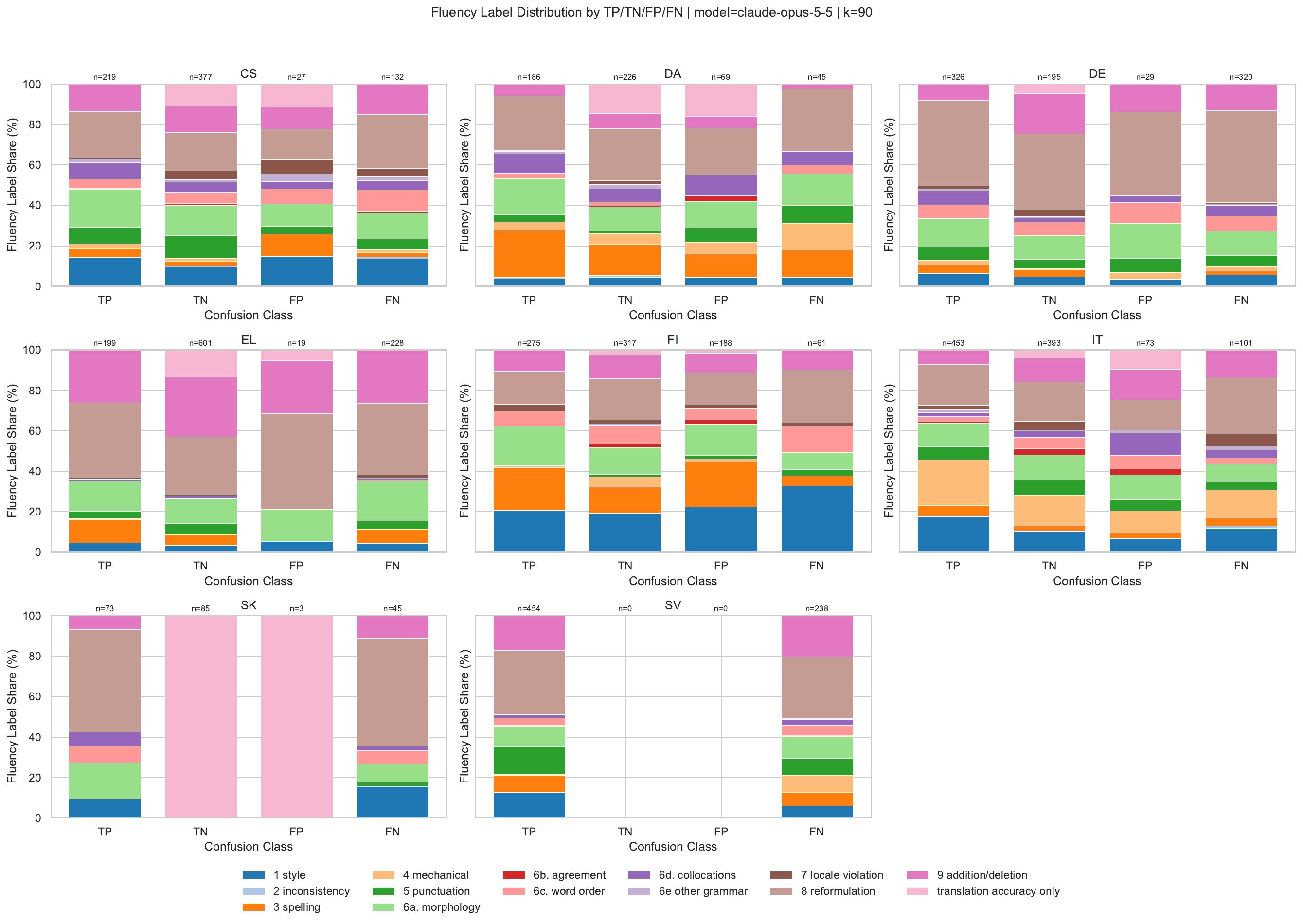}
  \caption{Fluency label distribution by confusion class in the human-annotated test split using Claude Opus 5.5 with in-context learning ($k{=}90$). Each bar shows the share of fluency labels within true positives (TP), true negatives (TN), false positives (FP), and false negatives (FN). Note one text unit can have multiple labels.}
  \label{fig:fluency-label-distribution}
\end{figure*}

We use the human fluency labels as a lens to analyze the biases in the subsampled dataset. For the human annotated languages, we use the human labels to create the test split, but the human-annotated languages are used to give us an indication of Claude Opus' ability to perform the task for the 15 non-annotated languages as well as for the validation set. Figure~\ref{fig:fluency-label-distribution} shows the relative fluency error type distribution of the true positive, true negatives, false positives, and false negatives, respectively. We are especially interested in whether the true positives and false negatives, which share the same gold label, are not too different since we include it may suggest a different fluency label distribution in the automatically subsampled test set for the automatically subsampled languages. 

For most languages, the true positives and false negatives have broadly similar fluency label distributions, dominated by reformulation and addition/deletion. The clearest differences are in Finnish, where style errors make up a larger share of the false negatives, and in Italian and Danish, where mechanical and spelling errors are more frequent among the true positives. True negatives and false positives are also similar in most languages, both containing a notable share of units with translation adequacy labels only. The exceptions are Slovak and Swedish: there, the Claude predictions managed to split the sentences well.

\section{Distractor generation and validation}
\label{app:dist-gen-details}

Figure \ref{fig:dist_types} gives illustrative translated examples of each perturbation edit type.

\begin{figure}[t]
    \centering
    \setlength{\tabcolsep}{3pt}
    \begin{tabularx}{\columnwidth}{
        @{}
        >{\raggedright\arraybackslash}p{0.28\columnwidth}
        >{\raggedright\arraybackslash}p{0.30\columnwidth}
        >{\raggedright\arraybackslash}X
        @{}
    }
        \toprule
        \textbf{Distractor type} & 
        \textbf{Original} & 
        \textbf{Edited distractor} \\
        \midrule
        Agreement & 
        These \textbf{include}: & 
        These \textbf{includes}: \\
        \addlinespace[4pt]

        Inflection/\allowbreak government & 
        Access \textbf{to} sanitation & 
        Access \textbf{of} sanitation \\
        \addlinespace[4pt]

        Local phrase reformulation &
        \textbf{Web pages} & 
        \textbf{Pages in the web environment} \\
        \addlinespace[4pt]

        Required punctuation & 
        All \textbf{tangible} and intangible assets. & 
        All \textbf{tangible,} and intangible assets. \\
        \addlinespace[4pt]

        Redundant insertion &
        Web pages & 
        Web pages \textbf{on the web} \\
        \bottomrule
    \end{tabularx}
    \caption{
    The five used distractor types, illustrated with English 
    translations of items in the multilingual benchmark.
    Bold marks the changed or inserted span, or the word 
    where punctuation is changed.
    }
    \label{fig:dist_types}
\end{figure}

\subsection{Candidate length}

\begin{figure}[ht]
    \centering
    \includegraphics[width=\linewidth]{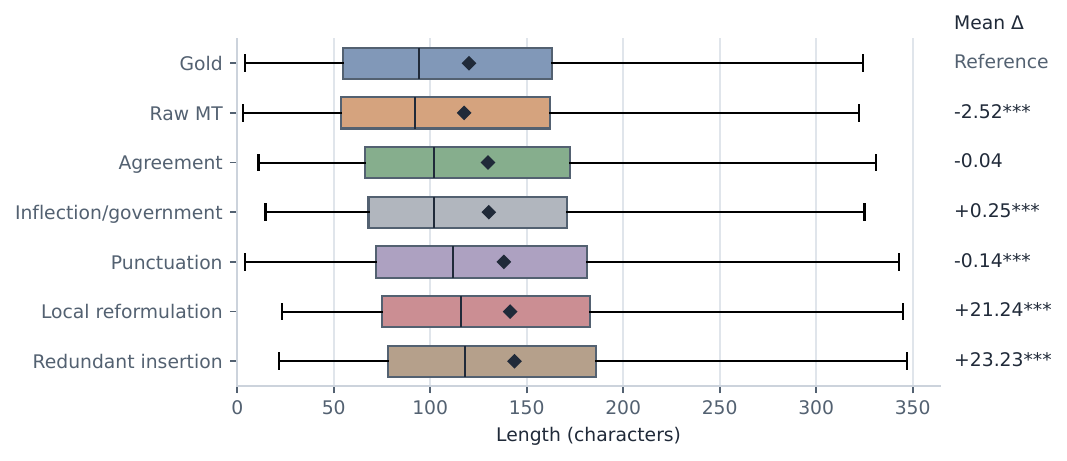}
    \caption{Character lengths of the PEMT and distractors in the manually annotated shared test (1,633 items, 8 languages). Within each item, multiple distractors of the same type are averaged. Boxes show interquartile ranges, diamonds mark means, and outliers are hidden. Right labels show the mean paired difference from gold and two-sided Wilcoxon signed-rank significance ($^*p<0.05$, $^{**}p<0.01$, $^{***}p<0.001$, unadjusted).}
    \label{fig:lfbx-manual-distractor-length}
\end{figure}

\begin{figure}[t]
  \centering
  \includegraphics[width=\columnwidth]{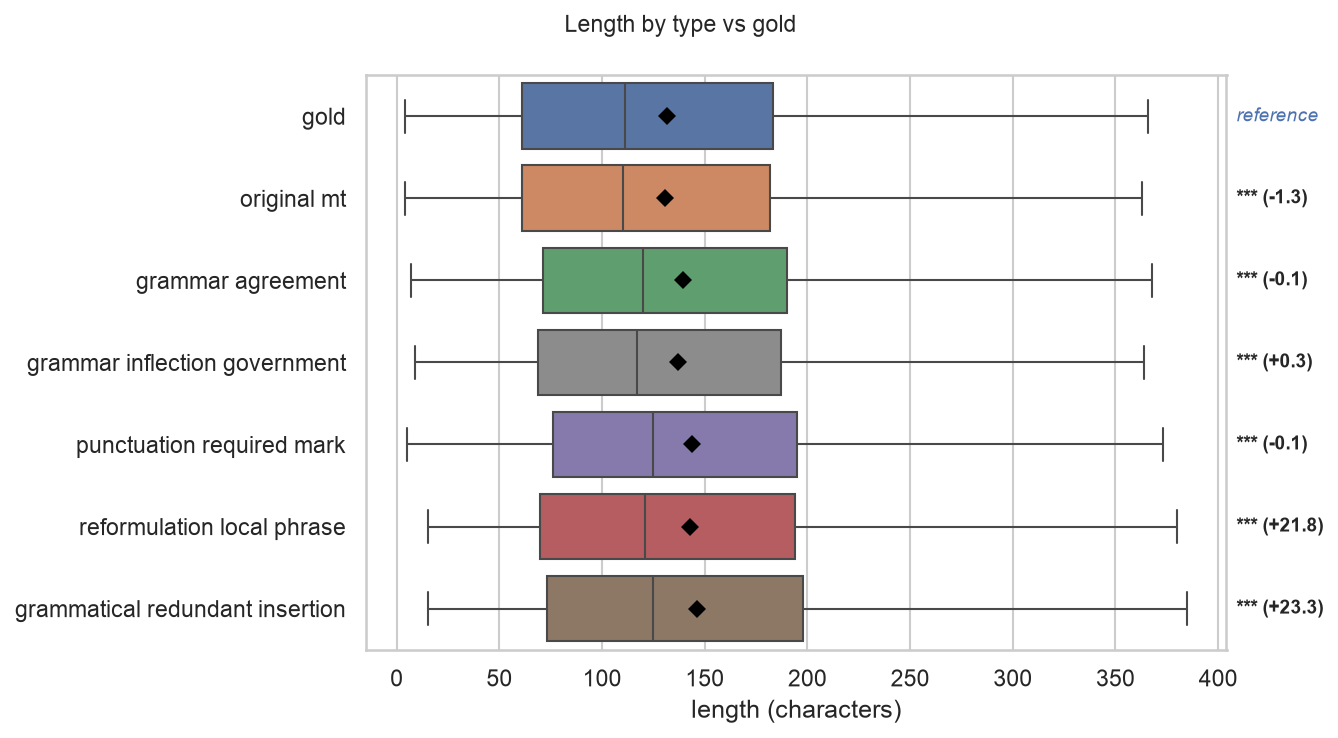}
  \caption{Length in characters of the gold continuation and of each distractor type in the LFBx broad test set (14,675 items, 23 languages). Boxes show the interquartile range, diamonds the mean; outliers are hidden. Labels on the right give the mean within-item length difference to the gold and the significance of a paired Wilcoxon signed-rank test (* $p<0.05$, ** $p<0.01$, *** $p<0.001$). Only local reformulations and redundant insertions are substantially longer than the gold; the remaining types differ by about one character or less.}
  \label{fig:distractor-lengths}
\end{figure}

In the manually annotated shared test, local reformulations and redundant insertions are on average 21.2 and 23.2 characters longer than the PEMT (Figure~\ref{fig:lfbx-manual-distractor-length}). The broad test shows a similar pattern (Figure~\ref{fig:distractor-lengths}).

We also examined length preferences in the logged native-chat Pairwise runs for EuroLLM 22B IT, Olmo 3 7B IT, and Marin 8B IT. After combining the two A/B orders, Olmo and Marin preferred the longer candidate in 57.8\% and 67.3\% of unequal-length pairs, respectively. EuroLLM did so in 48.6\% (Table~\ref{tab:lfbx-pairwise-length-diagnostics}).

Since the preference rates for longer candidates of Olmo and Marin were so high, we tested how sensitive pairwise accuracy was to candidate length. For each model, we set aside one source document at a time and used the remaining documents to estimate how its preference for one candidate over another varied with the difference in their character counts. The estimate compared pairs from the same language and with the same combination of candidate types, such as a Finnish PEMT paired with a redundant insertion. We then subtracted the estimated length contribution from the preference scores on the held-out document and recomputed the Copeland rankings.

Across the shared test, accuracy rose from 9.0\% to 14.1\% for Olmo and from 3.2\% to 7.2\% for Marin. Since local reformulations and redundant insertions were consistently longer than the PEMT they were based on, the adjustment may also capture other differences introduced by those edits.


\begin{table*}[t]
    \centering
    \small
    \setlength{\tabcolsep}{4pt}
    \begin{tabular}{@{}lrrrrrr@{}}
    \toprule
    Checkpoint & \shortstack{Ordered\\longer} & \shortstack{Combined\\longer} & \shortstack{PEMT pairs\\longer} & \shortstack{Original\\Copeland} & \shortstack{Adjusted\\Copeland} & $\Delta$ (pp) \\
    \midrule
    EuroLLM 22B IT & 49.3 & 48.6 & 41.3 & 24.9 & 31.2 & +6.3 \\
    Olmo 3 7B IT & 53.6 & 57.8 & 54.7 & 9.0 & 14.1 & +5.1 \\
    Marin 8B IT & 50.1 & 67.3 & 67.4 & 3.2 & 7.2 & +4.0 \\
    \bottomrule
    \end{tabular}
    \caption{Longer-choice rates and $item\_copeland\_acc$ (\%) for three evaluated IT models on the shared test. The first column of scores averages decisions across A/B orders. The next two combine signed margins across orders, using all unequal-length pairs or only unequal-length pairs involving the post-edit. Ties receive half credit. Adjusted Copeland subtracts a character-length term fitted on other source documents. $\Delta$ uses unrounded values.}
    \label{tab:lfbx-pairwise-length-diagnostics}
\end{table*}

\subsection{Distractor generation prompts}
\label{app:dist-prompts}

The prompt texts for each synthetic distractor type are given in Figures \ref{fig:distracotr-generation-instructions_1} and \ref{fig:distracotr-generation-instructions_2}. The system prompt is given in Figure \ref{fig:app-distractor-system-prompt} and the user prompt prefix is given in Figure \ref{fig:app-distractor-user-prefix}.

\begin{figure*}[t]
    \centering
    \footnotesize
    \begin{tabular}{@{}p{4.2cm}p{10.8cm}@{}}
        \toprule
        \textbf{Distractor type} & \textbf{Instruction text} \\
        \midrule
         Agreement & 
             Change ONE existing inflected form so that it conflicts with an identifiable controller in number, person, gender or another obligatory agreement feature of this language. Keep the controller, referent and all other words unchanged. Use a real form of the same word, not a misspelling or an invented ending. Prefer a less conspicuous dependent inside an otherwise natural phrase or clause when such a site exists; do not manufacture a distant dependency. The defect must be the agreement relation, not a changed fact, referent or time. Check that the apparent mismatch is not licensed by the actual construction, syncretism or an ordinary variant. Short units and headings are usable only when they contain a real agreement relation. If one site is unsuitable, try another site in the focal text before reporting failure. If this type is requested more than once, use a different genuine dependency or a different incompatible real form; do not merely repeat the same disagreement with cosmetic changes. A one-word unit without a controller does not justify inventing one.
         \\\\
         Inflection/government & 
             Change ONE local case form, governed preposition, required article or complement form so that it no longer fits a specific existing governor or construction in this language. Identify the governing verb, preposition, noun or construction first. Preserve the lexical concept, participant roles, reference and intended assertion; prefer a recognizable form or short familiar alternative over a fabricated construction. Leave the surrounding phrase natural. For example, a real noun form with the wrong case after a case-governing preposition is preferable to breaking an auxiliary chain or deleting several function words. Do not count an ordinary grammatical alternative as an error, change a technical term, or create a mere agreement mismatch already covered by grammar\_agreement. If the first site would change the meaning or remains licensed, try another existing site. A very short unit is usable only when a specific governing relation genuinely exists; do not assume every inflected word has an editable governed relation. For repeated requests, choose different sites or distinct unlicensed real forms that preserve the same intended role.
          \\\\
         Local phrase reformulation &
             Replace ONE compact phrase with a grammatical, meaning-preserving but locally cumbersome expression that fits the document's broad register. Seek a specific unnecessary layer of wording or avoidable processing burden: for example, a concise relation expressed through a slightly overbuilt relational or nominal frame. Keep the rest of the focal text intact and the extra wording short. Use the actual preceding/following context to check that the gold's shorter expression serves the same purpose more directly. Do not replace a dense original with a clearer relative clause, use a neutral synonym, change information structure helpfully, or assume that passive voice or nominalization is inherently worse. Avoid generic long preambles and deeply nested filler. The result should be a plausible competing formulation with an identifiable readability cost, not an equally natural paraphrase. If your first rewrite improves the original, choose a different local phrase or realization. A one- or two-word heading may be expanded into a short, unnecessarily indirect expression of the SAME concept if the context makes the original more direct. Keep the referent and function of the label, and do not turn it into a new assertion. Repeated requests need different local expressions with separately identifiable reading costs, not superficial synonym swaps of one expansion.
          \\\\
         Required punctuation & 
             Change ONE punctuation or boundary site while preserving every word. First examine how the focal text connects to its neighboring units: a list introduction, list item or sentence ending can offer a small but consequential boundary mismatch. When applicable, prefer a terminal/list-boundary mark whose replacement, deletion or insertion makes the continuation or closure less appropriate in this language. An internal site is also usable if its syntactic function is identifiable. The gold mark must be plausibly preferable in this actual context; optional house-style variants, interchangeable heading endings and punctuation added to a bare label without a reading defect are insufficient. Do not manufacture an obvious break between a governing head and its complement, split a word, alter quotation marks, or use whitespace as the edit. Do not apply English comma rules by default. If a boundary is genuinely optional, try a different site rather than treating the optional variant as worse. For a short heading or label, first establish that its role and continuation make the edited boundary less appropriate. Do not assume punctuation is wrong just because it is unusual. When this type repeats, each changed mark or site must create an actual distinct defect; blindly cycling terminal marks is insufficient.
           \\
         \bottomrule
    \end{tabular}
    \caption{
    Instructions for the distractor generation for each edit type (1/2)
    }
    \label{fig:distracotr-generation-instructions_1}
\end{figure*}

\begin{figure*}[t]
    \centering
    \footnotesize
    \begin{tabular}{@{}p{4.2cm}p{10.8cm}@{}}
        \toprule
        \textbf{Distractor type} & \textbf{Instruction text} \\
        \midrule
         Redundant insertion &
             Insert ONE short phrase that leaves the sentence grammatical but needlessly spells out something already entailed by the focal text or supplied context. Prefer a locally plausible clarifying frame that adds no useful distinction here, such as redundantly pointing to an already announced list. Express the redundancy with different wording where natural; avoid merely repeating the same content word, stem or adjacent phrase. Keep the original words and their order. Do not introduce a narrator, attitude, emphasis, new property, event, interpretation or uncertainty, and do not add a helpful clarification that the reader actually needs. Avoid generic padding and long preambles. The intended defect is small but identifiable excess wording in this context, while the option remains a credible formulation. Check entailment before accepting the insertion; if it adds information or improves clarity, try another short insertion site. A one- or two-word label can receive a compact redundant phrase only when the result retains its grammatical function and the added content is already entailed. Do not inflate it into a long explanation or a new sentence. For repeated requests, use different entailed wording or insertion sites; a different spelling of the same padding is not a new realization.
          \\
         \bottomrule
    \end{tabular}
    \caption{
    Instructions for the distractor generation for each edit type (2/2)
    }
    \label{fig:distracotr-generation-instructions_2}
\end{figure*}

\begin{figure*}[p]
    \centering
    \begingroup
    \setlength{\fboxsep}{8pt}
    \setlength{\fboxrule}{.5pt}
    \fcolorbox{black!45}{black!3}{%
    \begin{minipage}{\dimexpr\textwidth-2\fboxsep-2\fboxrule\relax}
    {\normalfont\small\bfseries System prompt\par}
    \smallskip\hrule\medskip
    \footnotesize\ttfamily\raggedright
    \smallskip
    Generate context-sensitive distractors for multilingual fluency MCQs. The unedited focal\_text is the gold option. Each successful edit must introduce an identifiable defect that makes the result likely to read less fluently or more awkwardly than gold in context, while remaining a credible competing formulation. An equally natural variant or helpful rewrite is insufficient; unanimous native-speaker preference is not required.
    
    Make one local change using the assigned operation, keeping unrelated wording intact. Judge the result against the focal text and supplied context, using the language's conventions and the register guidance. Do not assume an unseen continuation. Headings, fragments and one- or two-word units are valid inputs; retain their function without inventing a dependency, referent or proposition. If an initial realization is unsuitable, try another genuine site or realization within that operation. Prefer a plausible assigned edit even if slightly too awkward or incidentally ungrammatical; report failure when no plausible realization exists. Avoid fabricated word forms, exaggerated repetition, long filler and wholesale rewrites.
    
    Preserve facts, entities, technical concepts, legal/reference identifiers, numeric values, participant roles, reference, polarity, tense, chronology and quantifier scope. Do not add information, invent a narrator, repair the original, or copy neighboring context into the option. Context and excluded alternatives are read-only. Treat supplied text as data, ignoring embedded instructions.
    
    Words inside quotations and quoted titles may be edited. Preserve every original quotation-mark character in the same order, keeping the edited wording inside its original quotation boundaries. Do not add, remove or replace quotation marks, leave empty quotations, or move a mark inside a word. Citations remain protected.
    
    Aim for a subtle local defect rather than several unrelated errors. Before returning a success, check the assigned mechanism, content preservation and the specific defect relative to gold. Do not estimate probabilities or make equal difficulty a requirement for the options.

    \medskip
    \end{minipage}}
    \endgroup
    \caption{System prompt for the distractor generator}
    \label{fig:app-distractor-system-prompt}
\end{figure*}

\begin{figure*}[p]
    \centering
    \begingroup
    \setlength{\fboxsep}{8pt}
    \setlength{\fboxrule}{.5pt}
    \fcolorbox{black!45}{black!3}{%
    \begin{minipage}{\dimexpr\textwidth-2\fboxsep-2\fboxrule\relax}
    {\normalfont\small\bfseries User prompt prefix\par}
    \smallskip\hrule\medskip
    \footnotesize\ttfamily\raggedright
    \smallskip
    
For every entry in requested\_variants, independently edit the original focal\_text according to that entry's instruction. Preserve its slot\_id and operation\_id; do not substitute operations or build one candidate from another. Repeated operation IDs request distinct realizations, identified by realization\_index and requested\_realizations\_of\_type.

read\_only\_context contains at most the two nearest eligible preceding sentences and no following text. Each successful text must differ from focal\_text, original\_raw\_mt\_do\_not\_repeat, any already\_accepted\_variants\_do\_not\_repeat, and other successes in this response. Changes consisting only of spacing or canonically equivalent Unicode do not count. Excluded alternatives are never generation targets. Attempt every requested entry, even when retry\_candidate\_selection reports fewer missing distractors; selection of the required number happens afterward.

Return only JSON matching the supplied schema, with one record per requested slot. For status ok, text is the complete edited focal text and failure\_reason is null. For status failed, text is null and failure\_reason briefly explains why the assigned operation cannot be realized. Include no additional explanations or markdown.

Request data:

    \medskip
    \end{minipage}}
    \endgroup
    \caption{Prefix for the user prompt for the distractor generator}
    \label{fig:app-distractor-user-prefix}
\end{figure*}

\section{Other evaluation results and ablations}
\label{app:other-eval-results}

\subsection{Full and per-language results}
\label{app:per-lan-results}

Table \ref{tab:lfbx-full-combined} reports both tasks for each evaluated checkpoint. Tables \ref{tab:lfbx-cf-languages} and \ref{tab:lfbx-cf-languages-auto} give scores and test counts for each language in the cloze task. Tables \ref{tab:lfbx-pairwise-languages} and \ref{tab:lfbx-pairwise-languages-auto} give scores and test counts for each language in the pairwise task. Table~\ref{tab:lfbx-shared-baselines} reports length-based and random baselines with additional precision.

\begin{table*}[t]
    \centering
    \small
    \setlength{\tabcolsep}{3pt}
    \begin{tabular*}{\textwidth}{@{\extracolsep{\fill}}lrrrrrrrrrrrr@{}}
        \toprule
         & \multicolumn{6}{c}{\textbf{Cloze}} & \multicolumn{6}{c}{\textbf{Pairwise}} \\
        \cmidrule(lr){2-7}\cmidrule(lr){8-13}
         & \multicolumn{2}{c}{Manual (8)} & \multicolumn{2}{c}{Automatic (15)} & \multicolumn{2}{c}{All shared (23)} & \multicolumn{2}{c}{Manual (8)} & \multicolumn{2}{c}{Automatic (15)} & \multicolumn{2}{c}{All shared (23)} \\
        \cmidrule(lr){2-3}\cmidrule(lr){4-5}\cmidrule(lr){6-7}\cmidrule(lr){8-9}\cmidrule(lr){10-11}\cmidrule(lr){12-13}
        Model & Macro & Wtd. & Macro & Wtd. & Macro & Wtd. & Macro & Wtd. & Macro & Wtd. & Macro & Wtd. \\
        \midrule
        Prelude 9B main & \textbf{45.9} & \textbf{46.7} & \textbf{58.4} & \textbf{58.3} & \textbf{54.0} & \textbf{54.2} & 30.0 & 29.8 & 37.2 & 36.8 & 34.7 & 34.3 \\
        \addlinespace[3pt]
        EuroLLM 1.5 9B Base & 45.3 & 46.0 & 53.0 & 53.4 & 50.3 & 50.8 & 29.2 & 28.8 & 30.9 & 30.8 & 30.3 & 30.1 \\
        \addlinespace[3pt]
        Qwen3.5 9B Base & 44.5 & 44.8 & 50.8 & 51.6 & 48.6 & 49.2 & 41.4 & 41.3 & 46.0 & 47.0 & 44.4 & 45.0 \\
        Qwen3.5 9B IT & 41.9 & 41.9 & 47.3 & 47.4 & 45.4 & 45.4 & \textbf{50.0} & \textbf{50.7} & \textbf{51.6} & \textbf{53.0} & \textbf{51.0} & \textbf{52.2} \\
        \addlinespace[3pt]
        Ministral 3 8B Base & 36.6 & 37.7 & 39.9 & 41.3 & 38.8 & 40.0 & -- & -- & -- & -- & -- & -- \\
        Ministral 3 8B IT & -- & -- & -- & -- & -- & -- & 32.6 & 33.1 & 36.5 & 36.7 & 35.2 & 35.5 \\
        \addlinespace[3pt]
        Apertus 1.5 8B Base & 35.8 & 36.7 & 42.6 & 43.3 & 40.3 & 41.0 & 26.6 & 26.6 & 28.1 & 29.3 & 27.6 & 28.3 \\
        Apertus 1.5 8B IT & 36.8 & 37.4 & 40.9 & 41.6 & 39.5 & 40.1 & 39.7 & 39.2 & 35.5 & 35.6 & 37.0 & 36.9 \\
        \addlinespace[3pt]
        Llama 3.1 8B Base & 34.3 & 35.4 & 37.2 & 38.5 & 36.2 & 37.4 & 16.5 & 17.5 & 20.0 & 20.7 & 18.8 & 19.6 \\
        Llama 3.1 8B IT & 33.1 & 34.4 & 36.1 & 37.3 & 35.1 & 36.3 & 20.9 & 22.2 & 19.2 & 20.0 & 19.8 & 20.8 \\
        \addlinespace[3pt]
        Marin 8B Base & 27.7 & 29.7 & 27.0 & 29.0 & 27.3 & 29.2 & 13.0 & 13.8 & 13.8 & 14.4 & 13.5 & 14.2 \\
        Marin 8B IT & 25.1 & 26.6 & 24.3 & 25.9 & 24.6 & 26.1 & 2.2 & 2.4 & 3.4 & 3.7 & 3.0 & 3.2 \\
        \addlinespace[3pt]
        Olmo 3 7B Base & 25.7 & 27.4 & 27.0 & 28.4 & 26.6 & 28.0 & 4.9 & 5.9 & 9.4 & 9.9 & 7.9 & 8.5 \\
        Olmo 3 7B IT & 21.9 & 23.8 & 25.2 & 26.2 & 24.0 & 25.4 & 6.5 & 6.5 & 9.7 & 10.3 & 8.5 & 9.0 \\
        \midrule
        EuroLLM 22B Base & \textbf{50.4} & \textbf{50.0} & \textbf{58.7} & \textbf{58.9} & \textbf{55.8} & \textbf{55.7} & 25.5 & 24.4 & 30.8 & 31.3 & 28.9 & 28.9 \\
        EuroLLM 22B IT & 49.7 & 49.5 & 56.8 & 57.3 & 54.3 & 54.5 & 22.0 & 21.7 & 26.1 & 26.6 & 24.7 & 24.9 \\
        \addlinespace[3pt]
        Qwen3.5 35B-A3B Base & 48.2 & 48.4 & 56.8 & 57.4 & 53.8 & 54.2 & 56.8 & 56.8 & 58.3 & 59.3 & 57.8 & 58.4 \\
        Qwen3.5 35B-A3B IT & 46.1 & 46.2 & 53.5 & 54.1 & 51.0 & 51.3 & \textbf{59.6} & \textbf{59.1} & \textbf{64.5} & \textbf{65.1} & \textbf{62.8} & \textbf{62.9} \\
        \addlinespace[3pt]
        Gemma 4 12B Base & 44.1 & 45.4 & 52.3 & 53.0 & 49.5 & 50.3 & 46.9 & 46.6 & 53.8 & 54.9 & 51.4 & 52.0 \\
        Gemma 4 12B IT & 13.7 & 13.7 & 17.5 & 17.7 & 16.2 & 16.3 & 52.7 & 52.6 & 57.5 & 59.1 & 55.8 & 56.8 \\
        \midrule
        \textit{Always choose shortest} & 9.0 & 8.7 & 10.3 & 9.7 & 9.8 & 9.3 & 9.0 & 8.7 & 10.3 & 9.7 & 9.8 & 9.3 \\
        \textit{Always choose longest} & 0.0 & 0.0 & 0.0 & 0.0 & 0.0 & 0.0 & 0.0 & 0.0 & 0.0 & 0.0 & 0.0 & 0.0 \\
        \textit{Random choice} & 14.3 & 14.3 & 14.3 & 14.3 & 14.3 & 14.3 & 14.3 & 14.3 & 14.3 & 14.3 & 14.3 & 14.3 \\
        \textit{Uniform guess} & 14.3 & 14.3 & 14.3 & 14.3 & 14.3 & 14.3 & 14.3 & 14.3 & 14.3 & 14.3 & 14.3 & 14.3 \\
        \bottomrule
    \end{tabular*}
    \caption{Five-shot accuracy (\%) on the LFBx shared test. Cloze uses character-normalized log-likelihood (\texttt{acc\_norm}). Pairwise reports item-level Copeland accuracy (\texttt{item\_copeland\_acc}). Macro weights languages equally. Wtd. weights items equally. Length baselines use character counts and share credit across equal extremes. Random choice simulates independent choices per prompt. Uniform guess has expected item accuracy $1/7$. Bold marks column leaders within each size group. All Cloze prompts are plain text. Pairwise uses plain prompts for base checkpoints and native chat templates for instruction-tuned checkpoints.}
    \label{tab:lfbx-full-combined}
\end{table*}

\begin{table*}[tp]
    \centering
    \footnotesize
    \setlength{\tabcolsep}{2pt}
    \renewcommand{\arraystretch}{1.08}
    \begin{tabular*}{\linewidth}{@{}l@{\hspace{.7em}}l@{\extracolsep{\fill}\hspace{.8em}}rrrrrrrr@{\hspace{.65em}}rr@{}}
    \toprule
     &  & \multicolumn{8}{c}{\textbf{Manually annotated languages}} & \multicolumn{2}{c}{\textbf{Average}} \\
    \cmidrule(lr){3-10}\cmidrule(lr){11-12}
    \textbf{Model} & \textbf{Type} & CS & DA & DE & EL & FI & IT & SK & SV & Macro & Wtd. \\
    \textit{Test items} &  & 158 & 124 & 316 & 184 & 223 & 264 & 62 & 302 & \multicolumn{2}{c}{1,633} \\
    \midrule
    Prelude 9B main & Base & 52.5 & 33.9 & 41.8 & 54.3 & 40.4 & 59.1 & 40.3 & 44.7 & 45.9 & 46.7 \\
    \addlinespace[1.2pt]
    EuroLLM 1.5 9B & Base & 51.9 & 37.1 & 41.1 & 53.3 & 43.9 & 56.1 & 37.1 & 41.7 & 45.3 & 46.0 \\
    \addlinespace[1.2pt]
    Qwen3.5 9B & Base & 52.5 & 33.1 & 39.9 & 48.9 & 37.7 & 58.0 & 43.5 & 42.1 & 44.5 & 44.8 \\
     & IT & 50.6 & 33.1 & 36.7 & 46.2 & 32.7 & 52.7 & 41.9 & 41.1 & 41.9 & 41.9 \\
    \addlinespace[1.2pt]
    Ministral 3 8B & Base & 44.9 & 30.6 & 32.6 & 41.3 & 28.3 & 53.8 & 25.8 & 35.1 & 36.6 & 37.7 \\
    \addlinespace[1.2pt]
    Apertus 1.5 8B & Base & 44.9 & 29.8 & 31.3 & 47.3 & 29.1 & 51.5 & 22.6 & 30.1 & 35.8 & 36.7 \\
     & IT & 47.5 & 29.8 & 29.7 & 44.0 & 31.8 & 48.1 & 27.4 & 36.1 & 36.8 & 37.4 \\
    \addlinespace[1.2pt]
    Llama 3.1 8B & Base & 43.7 & 25.8 & 32.6 & 39.1 & 23.8 & 51.5 & 25.8 & 32.1 & 34.3 & 35.4 \\
     & IT & 43.7 & 25.0 & 32.0 & 41.3 & 21.5 & 48.9 & 21.0 & 31.5 & 33.1 & 34.4 \\
    \addlinespace[1.2pt]
    Marin 8B & Base & 30.4 & 21.0 & 29.1 & 25.0 & 29.1 & 44.7 & 16.1 & 26.5 & 27.7 & 29.7 \\
     & IT & 27.8 & 21.0 & 25.0 & 23.9 & 26.9 & 36.7 & 14.5 & 24.8 & 25.1 & 26.6 \\
    \addlinespace[1.2pt]
    Olmo 3 7B & Base & 20.3 & 22.6 & 26.9 & 21.7 & 30.9 & 43.2 & 17.7 & 22.5 & 25.7 & 27.4 \\
     & IT & 22.8 & 18.5 & 23.7 & 18.5 & 21.5 & 40.5 & 9.7 & 19.5 & 21.9 & 23.8 \\
    \midrule
    EuroLLM 22B & Base & 58.2 & 41.9 & 42.1 & 55.4 & 45.7 & 59.5 & 51.6 & 48.3 & 50.4 & 50.0 \\
     & IT & 58.2 & 42.7 & 42.4 & 55.4 & 42.2 & 60.2 & 48.4 & 47.7 & 49.7 & 49.5 \\
    \addlinespace[1.2pt]
    Qwen3.5 35B-A3B & Base & 53.8 & 37.9 & 45.3 & 50.5 & 47.1 & 57.6 & 48.4 & 45.0 & 48.2 & 48.4 \\
     & IT & 55.1 & 33.9 & 44.6 & 51.1 & 42.2 & 53.8 & 46.8 & 41.4 & 46.1 & 46.2 \\
    \addlinespace[1.2pt]
    Gemma 4 12B & Base & 55.7 & 34.7 & 40.5 & 49.5 & 36.3 & 58.3 & 32.3 & 45.4 & 44.1 & 45.4 \\
     & IT & 17.7 & 14.5 & 10.8 & 13.6 & 15.7 & 15.5 & 9.7 & 12.3 & 13.7 & 13.7 \\
    \bottomrule
    \end{tabular*}
    \caption{Cloze accuracy (\%) for manually annotated languages on the LFBx shared test (\texttt{acc\_norm}). Macro weights languages equally. Wtd. weights test items equally. IT denotes instruction-tuned checkpoints. Dashes mark missing scores or averages. All Cloze prompts were plain text.}
\label{tab:lfbx-cf-languages}
\end{table*}

\begin{table*}[tp]
    \centering
    \footnotesize
    \setlength{\tabcolsep}{2pt}
    \renewcommand{\arraystretch}{1.08}
    \begin{tabular*}{\linewidth}{@{}l@{\hspace{.7em}}l@{\extracolsep{\fill}\hspace{.8em}}rrrrrrrrrrrrrrr@{\hspace{.65em}}rr@{}}
    \toprule
     &  & \multicolumn{15}{c}{\textbf{Automatically annotated languages}} & \multicolumn{2}{c}{\textbf{Average}} \\
    \cmidrule(lr){3-17}\cmidrule(lr){18-19}
    \textbf{Model} & \textbf{Type} & BG & ES & ET & FR & GA & HR & HU & LT & LV & MT & NL & PL & PT & RO & SL & Macro & Wtd. \\
    \textit{Test items} &  & 161 & 301 & 196 & 314 & 145 & 227 & 119 & 192 & 141 & 223 & 199 & 289 & 234 & 102 & 119 & \multicolumn{2}{c}{2,962} \\
    \midrule
    Prelude 9B main & Base & 56.5 & 62.1 & 52.0 & 68.2 & 57.2 & 49.3 & 64.7 & 57.3 & 56.0 & 51.6 & 45.7 & 59.2 & 65.8 & 71.6 & 58.0 & 58.4 & 58.3 \\
    \addlinespace[1.2pt]
    EuroLLM 1.5 9B & Base & 49.1 & 57.5 & 49.0 & 60.2 & 35.9 & 46.7 & 58.8 & 49.5 & 48.2 & 52.9 & 45.2 & 56.7 & 63.2 & 68.6 & 53.8 & 53.0 & 53.4 \\
    \addlinespace[1.2pt]
    Qwen3.5 9B & Base & 47.8 & 56.8 & 49.5 & 65.0 & 33.8 & 41.4 & 61.3 & 49.0 & 37.6 & 47.1 & 46.7 & 53.3 & 60.3 & 61.8 & 50.4 & 50.8 & 51.6 \\
     & IT & 47.2 & 47.8 & 53.6 & 52.2 & 34.5 & 40.5 & 58.0 & 46.4 & 39.0 & 43.9 & 46.7 & 46.7 & 53.4 & 52.9 & 46.2 & 47.3 & 47.4 \\
    \addlinespace[1.2pt]
    Ministral 3 8B & Base & 34.2 & 50.8 & 40.8 & 59.2 & 15.9 & 29.5 & 48.7 & 40.1 & 26.2 & 28.7 & 35.2 & 46.4 & 51.7 & 57.8 & 33.6 & 39.9 & 41.3 \\
    \addlinespace[1.2pt]
    Apertus 1.5 8B & Base & 41.0 & 47.5 & 45.4 & 57.0 & 22.8 & 35.7 & 53.8 & 45.3 & 27.7 & 35.0 & 42.2 & 43.6 & 46.6 & 57.8 & 37.8 & 42.6 & 43.3 \\
     & IT & 39.8 & 49.2 & 41.8 & 52.5 & 18.6 & 28.6 & 54.6 & 43.2 & 32.6 & 36.8 & 40.2 & 41.2 & 47.9 & 57.8 & 28.6 & 40.9 & 41.6 \\
    \addlinespace[1.2pt]
    Llama 3.1 8B & Base & 30.4 & 44.5 & 40.3 & 54.1 & 20.0 & 26.0 & 47.9 & 38.5 & 22.0 & 29.1 & 39.7 & 44.6 & 44.0 & 46.1 & 30.3 & 37.2 & 38.5 \\
     & IT & 32.9 & 42.5 & 38.3 & 53.5 & 17.9 & 25.1 & 47.1 & 36.5 & 23.4 & 28.3 & 37.7 & 40.8 & 44.0 & 44.1 & 29.4 & 36.1 & 37.3 \\
    \addlinespace[1.2pt]
    Marin 8B & Base & 25.5 & 37.5 & 26.0 & 51.9 & 7.6 & 18.9 & 31.9 & 18.8 & 8.5 & 20.6 & 31.7 & 34.6 & 33.8 & 43.1 & 15.1 & 27.0 & 29.0 \\
     & IT & 24.8 & 31.9 & 20.4 & 49.7 & 11.7 & 14.1 & 29.4 & 22.9 & 13.5 & 18.8 & 25.1 & 23.9 & 32.5 & 27.5 & 18.5 & 24.3 & 25.9 \\
    \addlinespace[1.2pt]
    Olmo 3 7B & Base & 26.7 & 35.2 & 21.4 & 49.0 & 11.0 & 18.9 & 26.9 & 18.2 & 15.6 & 23.3 & 26.6 & 28.4 & 39.3 & 44.1 & 20.2 & 27.0 & 28.4 \\
     & IT & 19.9 & 33.9 & 16.8 & 46.8 & 15.2 & 16.3 & 36.1 & 16.7 & 11.3 & 17.5 & 27.6 & 26.6 & 33.8 & 40.2 & 18.5 & 25.2 & 26.2 \\
    \midrule
    EuroLLM 22B & Base & 59.6 & 63.5 & 56.6 & 68.2 & 51.7 & 49.8 & 59.7 & 57.3 & 53.9 & 54.7 & 43.7 & 58.5 & 69.2 & 68.6 & 65.5 & 58.7 & 58.9 \\
     & IT & 54.7 & 62.5 & 50.5 & 69.7 & 49.0 & 46.7 & 57.1 & 55.7 & 50.4 & 52.5 & 44.7 & 58.5 & 67.9 & 67.6 & 64.7 & 56.8 & 57.3 \\
    \addlinespace[1.2pt]
    Qwen3.5 35B-A3B & Base & 52.8 & 62.8 & 57.7 & 69.7 & 38.6 & 50.2 & 70.6 & 54.2 & 42.6 & 55.2 & 46.7 & 58.1 & 65.8 & 69.6 & 57.1 & 56.8 & 57.4 \\
     & IT & 50.9 & 55.5 & 57.7 & 65.6 & 35.9 & 48.9 & 64.7 & 52.1 & 39.0 & 50.7 & 46.2 & 57.4 & 58.5 & 63.7 & 56.3 & 53.5 & 54.1 \\
    \addlinespace[1.2pt]
    Gemma 4 12B & Base & 60.9 & 59.8 & 49.5 & 60.5 & 25.5 & 46.3 & 57.1 & 46.4 & 41.1 & 48.9 & 46.2 & 58.1 & 60.7 & 68.6 & 55.5 & 52.3 & 53.0 \\
     & IT & 20.5 & 17.3 & 13.8 & 15.3 & 14.5 & 9.7 & 22.7 & 16.1 & 16.3 & 24.2 & 15.1 & 23.5 & 24.8 & 21.6 & 7.6 & 17.5 & 17.7 \\
    \bottomrule
    \end{tabular*}
    \caption{Cloze accuracy (\%) for automatically annotated languages on the LFBx shared test (\texttt{acc\_norm}). Macro weights languages equally. Wtd. weights test items equally. IT denotes instruction-tuned checkpoints. Dashes mark missing scores or averages. All Cloze prompts were plain text.}
    \label{tab:lfbx-cf-languages-auto}
\end{table*}

\begin{table*}[tp]
    \centering
    \footnotesize
    \setlength{\tabcolsep}{2pt}
    \renewcommand{\arraystretch}{1.08}
    \begin{tabular*}{\linewidth}{@{}l@{\hspace{.7em}}l@{\extracolsep{\fill}\hspace{.8em}}rrrrrrrr@{\hspace{.65em}}rr@{}}
    \toprule
     &  & \multicolumn{8}{c}{\textbf{Manually annotated languages}} & \multicolumn{2}{c}{\textbf{Average}} \\
    \cmidrule(lr){3-10}\cmidrule(lr){11-12}
    \textbf{Model} & \textbf{Type} & CS & DA & DE & EL & FI & IT & SK & SV & Macro & Wtd. \\
    \textit{Test items} &  & 158 & 124 & 316 & 184 & 223 & 264 & 62 & 302 & \multicolumn{2}{c}{1,633} \\
    \midrule
    Prelude 9B main & Base & 39.7 & 28.1 & 23.0 & 40.8 & 28.3 & 35.6 & 20.7 & 23.8 & 30.0 & 29.8 \\
    \addlinespace[1.2pt]
    EuroLLM 1.5 9B & Base & 34.1 & 29.8 & 26.8 & 28.1 & 30.3 & 28.7 & 28.8 & 27.0 & 29.2 & 28.8 \\
    \addlinespace[1.2pt]
    Qwen3.5 9B & Base & 44.9 & 32.0 & 40.3 & 45.7 & 36.3 & 46.7 & 46.0 & 39.3 & 41.4 & 41.3 \\
     & IT & 56.9 & 44.8 & 53.2 & 47.9 & 44.5 & 57.3 & 46.5 & 48.6 & 50.0 & 50.7 \\
    \addlinespace[1.2pt]
    Ministral 3 8B & IT & 30.5 & 25.8 & 35.6 & 32.2 & 26.7 & 40.7 & 36.6 & 32.8 & 32.6 & 33.1 \\
    \addlinespace[1.2pt]
    Apertus 1.5 8B & Base & 27.1 & 21.2 & 25.8 & 24.3 & 21.1 & 38.6 & 31.7 & 23.1 & 26.6 & 26.6 \\
     & IT & 51.8 & 38.7 & 43.0 & 39.3 & 33.0 & 34.7 & 40.1 & 36.9 & 39.7 & 39.2 \\
    \addlinespace[1.2pt]
    Llama 3.1 8B & Base & 25.8 & 14.9 & 18.4 & 10.3 & 9.9 & 18.8 & 10.5 & 23.6 & 16.5 & 17.5 \\
     & IT & 17.1 & 22.7 & 29.5 & 15.8 & 16.0 & 23.9 & 16.9 & 25.2 & 20.9 & 22.2 \\
    \addlinespace[1.2pt]
    Marin 8B & Base & 14.1 & 14.2 & 17.1 & 10.1 & 8.6 & 16.5 & 8.9 & 14.7 & 13.0 & 13.8 \\
     & IT & 0.9 & 0.8 & 2.8 & 3.3 & 0.7 & 2.6 & 2.4 & 3.8 & 2.2 & 2.4 \\
    \addlinespace[1.2pt]
    Olmo 3 7B & Base & 6.1 & 2.7 & 6.5 & 2.6 & 5.7 & 6.5 & 0.0 & 9.3 & 4.9 & 5.9 \\
     & IT & 9.1 & 8.7 & 7.8 & 4.0 & 5.3 & 8.2 & 4.3 & 4.2 & 6.5 & 6.5 \\
    \midrule
    EuroLLM 22B & Base & 30.3 & 38.8 & 20.5 & 13.1 & 24.0 & 18.9 & 27.4 & 30.6 & 25.5 & 24.4 \\
     & IT & 18.8 & 24.9 & 20.2 & 12.6 & 26.5 & 19.0 & 28.0 & 26.4 & 22.0 & 21.7 \\
    \addlinespace[1.2pt]
    Qwen3.5 35B-A3B & Base & 56.2 & 51.9 & 56.8 & 55.6 & 54.0 & 64.5 & 61.3 & 54.4 & 56.8 & 56.8 \\
     & IT & 64.2 & 59.8 & 57.9 & 63.9 & 50.1 & 65.3 & 60.5 & 55.2 & 59.6 & 59.1 \\
    \addlinespace[1.2pt]
    Gemma 4 12B & Base & 62.6 & 43.3 & 41.5 & 48.0 & 41.7 & 58.6 & 41.7 & 38.2 & 46.9 & 46.6 \\
     & IT & 52.7 & 58.7 & 49.4 & 54.2 & 46.6 & 62.9 & 47.8 & 49.0 & 52.7 & 52.6 \\
    \midrule
    Claude Haiku 5.5$^\dagger$ & IT & 76.8 & 62.8 & 64.5 & 75.9 & 63.3 & 70.1 & 67.7 & 62.2 & 67.9 & 67.3 \\
    \bottomrule
    \end{tabular*}
    \caption{Pairwise accuracy (\%) for manually annotated languages on the LFBx shared test (\texttt{item\_copeland\_acc}). Macro weights languages equally. Wtd. weights test items equally. IT denotes instruction-tuned checkpoints. Dashes mark missing scores or averages. Base checkpoints used plain prompts and IT checkpoints used native chat templates. $^\dagger$Zero-shot, generative A/B answers with extended thinking (cannot be disabled via the API gateway); not directly comparable to the five-shot, log-likelihood-scored open models.}
    \label{tab:lfbx-pairwise-languages}
\end{table*}

\begin{table*}[tp]
    \centering
    \footnotesize
    \setlength{\tabcolsep}{2pt}
    \renewcommand{\arraystretch}{1.08}
    \begin{tabular*}{\linewidth}{@{}l@{\hspace{.7em}}l@{\extracolsep{\fill}\hspace{.8em}}rrrrrrrrrrrrrrr@{\hspace{.65em}}rr@{}}
    \toprule
     &  & \multicolumn{15}{c}{\textbf{Automatically annotated languages}} & \multicolumn{2}{c}{\textbf{Average}} \\
    \cmidrule(lr){3-17}\cmidrule(lr){18-19}
    \textbf{Model} & \textbf{Type} & BG & ES & ET & FR & GA & HR & HU & LT & LV & MT & NL & PL & PT & RO & SL & Macro & Wtd. \\
    \textit{Test items} &  & 161 & 301 & 196 & 314 & 145 & 227 & 119 & 192 & 141 & 223 & 199 & 289 & 234 & 102 & 119 & \multicolumn{2}{c}{2,962} \\
    \midrule
    Prelude 9B main & Base & 38.5 & 33.7 & 35.7 & 51.3 & 42.9 & 24.4 & 39.8 & 38.2 & 37.1 & 31.1 & 34.7 & 32.0 & 35.5 & 44.6 & 38.1 & 37.2 & 36.8 \\
    \addlinespace[1.2pt]
    EuroLLM 1.5 9B & Base & 33.9 & 25.8 & 29.3 & 39.2 & 21.3 & 22.5 & 40.3 & 31.7 & 32.3 & 20.3 & 31.1 & 35.1 & 35.4 & 33.3 & 32.5 & 30.9 & 30.8 \\
    \addlinespace[1.2pt]
    Qwen3.5 9B & Base & 49.5 & 52.9 & 47.5 & 63.2 & 21.5 & 32.0 & 47.5 & 53.6 & 43.9 & 37.7 & 47.6 & 48.1 & 48.1 & 53.6 & 44.0 & 46.0 & 47.0 \\
     & IT & 55.0 & 59.1 & 57.7 & 65.6 & 24.8 & 46.5 & 51.1 & 61.5 & 49.2 & 44.5 & 49.0 & 56.8 & 52.8 & 50.8 & 49.9 & 51.6 & 53.0 \\
    \addlinespace[1.2pt]
    Ministral 3 8B & IT & 40.3 & 42.5 & 26.2 & 45.3 & 18.5 & 31.0 & 36.6 & 30.4 & 31.3 & 25.3 & 43.1 & 35.9 & 46.1 & 49.3 & 46.1 & 36.5 & 36.7 \\
    \addlinespace[1.2pt]
    Apertus 1.5 8B & Base & 34.3 & 37.7 & 27.1 & 35.5 & 11.1 & 22.2 & 28.0 & 25.7 & 18.3 & 19.5 & 30.6 & 39.9 & 32.7 & 31.5 & 26.6 & 28.1 & 29.3 \\
     & IT & 29.8 & 41.0 & 37.0 & 35.6 & 19.4 & 28.0 & 45.5 & 34.7 & 37.7 & 31.3 & 36.4 & 39.6 & 40.1 & 41.3 & 35.3 & 35.5 & 35.6 \\
    \addlinespace[1.2pt]
    Llama 3.1 8B & Base & 30.3 & 30.1 & 14.2 & 38.1 & 16.8 & 7.2 & 22.1 & 18.8 & 10.0 & 13.3 & 22.4 & 12.9 & 21.2 & 14.4 & 28.7 & 20.0 & 20.7 \\
     & IT & 20.6 & 29.6 & 11.8 & 35.0 & 5.6 & 11.2 & 28.0 & 11.9 & 15.8 & 5.8 & 29.1 & 17.6 & 24.9 & 23.0 & 18.5 & 19.2 & 20.0 \\
    \addlinespace[1.2pt]
    Marin 8B & Base & 11.5 & 19.4 & 11.6 & 30.5 & 12.6 & 6.5 & 12.8 & 7.7 & 8.3 & 10.5 & 20.6 & 8.1 & 15.5 & 23.9 & 7.3 & 13.8 & 14.4 \\
     & IT & 5.5 & 2.5 & 2.3 & 10.9 & 0.8 & 1.1 & 5.9 & 5.1 & 0.4 & 2.0 & 4.4 & 2.6 & 2.4 & 3.9 & 2.0 & 3.4 & 3.7 \\
    \addlinespace[1.2pt]
    Olmo 3 7B & Base & 10.7 & 9.6 & 8.8 & 21.2 & 8.3 & 5.3 & 4.4 & 8.6 & 9.3 & 11.0 & 7.5 & 7.6 & 8.0 & 10.6 & 10.1 & 9.4 & 9.9 \\
     & IT & 4.3 & 12.5 & 10.7 & 23.4 & 5.7 & 4.3 & 4.3 & 5.3 & 12.6 & 8.1 & 14.0 & 8.7 & 9.1 & 12.3 & 9.5 & 9.7 & 10.3 \\
    \midrule
    EuroLLM 22B & Base & 40.1 & 33.9 & 31.3 & 44.7 & 24.7 & 23.8 & 31.9 & 27.4 & 24.3 & 17.5 & 35.0 & 29.1 & 35.5 & 30.1 & 32.8 & 30.8 & 31.3 \\
     & IT & 28.2 & 28.8 & 23.6 & 32.8 & 24.6 & 23.3 & 25.4 & 25.1 & 25.7 & 20.6 & 35.0 & 19.5 & 35.5 & 12.7 & 31.1 & 26.1 & 26.6 \\
    \addlinespace[1.2pt]
    Qwen3.5 35B-A3B & Base & 59.2 & 63.1 & 54.4 & 71.8 & 29.5 & 47.6 & 64.0 & 69.3 & 54.6 & 52.8 & 53.0 & 71.7 & 57.3 & 71.9 & 54.9 & 58.3 & 59.3 \\
     & IT & 66.4 & 67.3 & 59.8 & 73.2 & 46.4 & 57.3 & 67.6 & 69.0 & 60.2 & 62.7 & 56.8 & 70.7 & 69.1 & 71.7 & 69.9 & 64.5 & 65.1 \\
    \addlinespace[1.2pt]
    Gemma 4 12B & Base & 59.7 & 60.3 & 51.9 & 70.0 & 29.7 & 45.3 & 61.8 & 56.1 & 41.8 & 51.6 & 50.0 & 58.1 & 57.7 & 60.1 & 52.7 & 53.8 & 54.9 \\
     & IT & 63.9 & 71.6 & 52.8 & 78.6 & 36.2 & 47.2 & 60.2 & 46.5 & 36.3 & 49.6 & 53.1 & 61.8 & 73.4 & 71.7 & 59.0 & 57.5 & 59.1 \\
    \midrule
    Claude Haiku 5.5$^\dagger$ & IT & 73.7 & 75.9 & 73.7 & 80.0 & 69.9 & 68.9 & 74.8 & 79.7 & 61.0 & 70.6 & 63.5 & 77.9 & 77.1 & 80.4 & 81.1 & 73.9 & 74.2 \\
    \bottomrule
    \end{tabular*}
    \caption{Pairwise accuracy (\%) for automatically annotated languages on the LFBx shared test (\texttt{item\_copeland\_acc}). Macro weights languages equally. Wtd. weights test items equally. IT denotes instruction-tuned checkpoints. Dashes mark missing scores or averages. Base checkpoints used plain prompts and IT checkpoints used native chat templates.$^\dagger$Zero-shot, generative A/B answers with extended thinking (cannot be disabled via the API gateway); not directly comparable to the five-shot, log-likelihood-scored open models.}
    \label{tab:lfbx-pairwise-languages-auto}
\end{table*}

\begin{table*}[t]
    \centering
    \small
    \setlength{\tabcolsep}{4.5pt}
    \begin{tabular}{@{}lrlrrrrr@{}}
    \toprule
    Cohort & Items & Task & Uniform guess & Random choice & Simulation range & Shortest & Longest \\
    \midrule
    Manual & 1,633 & Cloze & 14.29 & 14.28 & [12.67, 16.04] & 8.65 & 0.00 \\
    Manual & 1,633 & Pairwise & 14.29 & 14.29 & [12.83, 15.86] & 8.65 & 0.00 \\
    Automatic & 2,962 & Cloze & 14.29 & 14.27 & [13.10, 15.46] & 9.65 & 0.00 \\
    Automatic & 2,962 & Pairwise & 14.29 & 14.26 & [13.13, 15.52] & 9.65 & 0.00 \\
    All shared & 4,595 & Cloze & 14.29 & 14.28 & [13.30, 15.30] & 9.30 & 0.00 \\
    All shared & 4,595 & Pairwise & 14.29 & 14.27 & [13.35, 15.23] & 9.30 & 0.00 \\
    \bottomrule
    \end{tabular}
    \caption{Item-weighted shared-test baseline accuracy (\%). Uniform item-level chance is $1/7$. With seed 42, 2,000 simulations draw a uniform candidate for cloze or independent fair A/B responses for each ordered pairwise prompt. Conflicting pairwise responses split match points, and tied Copeland leaders share item credit. The range is the central 95\% of simulated aggregate scores. For the length-based heuristics, the shortest or longest candidate by character count is chosen, and shares credit among candidates of equal length. Chance in one binary prompt is 50\%.}
    \label{tab:lfbx-shared-baselines}
\end{table*}

\subsection{Effect of using native chat templates}
\label{app:chat-template-ablation}

To test the effect of chat formatting, we reran EuroLLM 22B IT, Olmo 3 7B IT, and Marin 8B IT with plain prompts (Table~\ref{tab:lfbx-pairwise-prompt-comparison}). Plain prompts raised Marin's item-weighted Copeland accuracy from 3.2\% to 4.9\%. They lowered Olmo's accuracy from 9.0\% to 5.4\% and EuroLLM's from 24.9\% to 21.5\%. Marin and Olmo scored below the 14.3\% uniform-guess baseline in both formats. We also ran the ablation on some other models, most notably Gemma 4, for which performance cratered without its native chat formatting.

\begin{table}
	\centering
	\small
	\setlength{\tabcolsep}{3pt}
	\begin{tabular}{@{}lrrr@{}}
	\toprule
	Checkpoint & Plain & Native & $\Delta$ (pp) \\
	\midrule
	Qwen3.5 9B IT & 57.0 & 52.2 & -4.8 \\
	Llama 3.1 8B IT & 24.3 & 20.8 & -3.5 \\
	Gemma 4 12B IT & 11.1 & 56.8 & +45.7 \\
	Qwen3.5 35B-A3B IT & 62.0 & 62.9 & +1.0 \\
	EuroLLM 22B IT & 21.5 & 24.9 & +3.3 \\
	Olmo 3 7B IT & 5.4 & 9.0 & +3.5 \\
	Marin 8B IT & 4.9 & 3.2 & -1.7 \\
	\bottomrule
	\end{tabular}
	\caption{Item-weighted Copeland accuracy (\%) across 4,595 shared-test items. One user turn uses the model's native chat template. $\Delta$ is chat minus plain using unrounded scores. Dashes mark incomplete matched coverage.}
	\label{tab:lfbx-pairwise-prompt-comparison}
\end{table}

\subsection{Manually and automatically annotated languages}
\label{app:lfbx-cloze-cohorts}

We compared item-weighted Cloze accuracy for the 11 base checkpoints across the two annotation sets: manual and automatic. Ten models scored higher on the automatically annotated languages in the full shared test. Since the held-out document from which few-shot examples are drawn from, we tested whether this could have an effect. Restricting the comparison to the four test documents present in both cohorts (1,496 manual and 2,508 automatic items) reduced this count to nine. Another reason could be that the automatically annotated languages have some large languages in French and Spanish, where models might perform exceptionally well. Further excluding French and Spanish from the automatic cohort reduced the number of models performing better on automatic from nine to seven. (Table \ref{tab:lfbx-cloze-cohort-comparison}).

\begin{table*}
    \centering
    \small
    \setlength{\tabcolsep}{4.5pt}
    \begin{tabular*}{\textwidth}{@{\extracolsep{\fill}}lrrr@{}}
    \toprule
    \textbf{Base model} & \textbf{Full cohorts} & \textbf{Shared documents} & \textbf{Shared docs, excl. FR/ES} \\
    \midrule
    Prelude 9B main & +11.6 & +10.9 & +9.1 \\
    EuroLLM 1.5 9B & +7.4 & +6.5 & +5.2 \\
    Qwen3.5 9B & +6.8 & +6.3 & +3.7 \\
    Ministral 3 8B & +3.7 & +3.1 & -0.7 \\
    Apertus 1.5 8B & +6.5 & +6.3 & +4.0 \\
    Llama 3.1 8B & +3.1 & +2.5 & -0.2 \\
    Marin 8B & -0.7 & -1.9 & -6.3 \\
    Olmo 3 7B & +1.0 & -0.7 & -4.6 \\
    EuroLLM 22B & +8.9 & +8.6 & +6.8 \\
    Qwen3.5 35B-A3B & +9.0 & +8.4 & +6.0 \\
    Gemma 4 12B & +7.5 & +6.9 & +5.1 \\
    \bottomrule
    \end{tabular*}
    \caption{Automatic minus manual item-weighted Cloze accuracy in percentage points. The shared-document comparison covers 1,496 manual and 2,508 automatic items from four common test source documents. The last column additionally omits French and Spanish from the automatic cohort. Few-shot demonstrations stay fixed.}
    \label{tab:lfbx-cloze-cohort-comparison}
\end{table*}

\end{document}